\documentclass[10pt,twocolumn,letterpaper]{article}
\usepackage[T1]{fontenc}   

\usepackage{wacv}                         

\usepackage{multirow}
\usepackage{enumitem}
\usepackage{amsthm}
\usepackage{float}      
\usepackage{algorithm}
\usepackage{algpseudocode}
\newtheorem{proposition}{Proposition}

\usepackage{pgfplots}   
\pgfplotsset{compat=1.17}
\usepgfplotslibrary{groupplots}
\usetikzlibrary{arrows.meta,calc,positioning}
\definecolor{uvours}{HTML}{257DE0}   
\definecolor{uvpose}{HTML}{F47230}   
\definecolor{uvuntr}{HTML}{00B894}   
\definecolor{uvgray}{HTML}{8D96A0}   
\definecolor{uvink}{HTML}{1B2333}
\definecolor{uvsoft}{HTML}{5C677D}
\definecolor{uvgrid}{HTML}{E4E7EB}

\definecolor{wacvblue}{rgb}{0.21,0.49,0.74}
\usepackage[pagebackref,breaklinks,colorlinks,allcolors=wacvblue]{hyperref}
\usepackage[capitalize,nameinlink]{cleveref}

\def\wacvPaperID{*****}
\def\confName{WACV}
\def\confYear{2027}

\newcommand{\bp}{\mathbf{p}}
\newcommand{\R}{\mathbb{R}}
\newcommand{\E}{\mathbb{E}}

\setlist{nosep,leftmargin=*}
\makeatletter
\renewcommand\paragraph{\@startsection{paragraph}{4}{\z@}{1.1ex \@plus .3ex \@minus .1ex}{-1em}{\normalfont\normalsize\bfseries}}
\makeatother
\begin{document}

\title{Seeing Behind the Frames: Amortized Scene Completion from Sparse Posed Views
with Depth-Distilled, Geometry-Prior Attention}

\author{Sanjeev M\\
New York University\\
New York, USA\\
{\tt\small sm13999@nyu.edu}
\and
Vinay C\\
New York University\\
New York, USA\\
{\tt\small vc2907@nyu.edu}
\and
Sharanya GS\\
New York University\\
New York, USA\\
{\tt\small sgs10045@nyu.edu}
\and
Ashish R\\
New York University\\
New York, USA\\
{\tt\small at6461@nyu.edu}
}

\maketitle

\begin{abstract}
A few photos of a room show only part of it, yet people readily guess what lies behind the sofa.
Recent 3D foundation models rebuild the \emph{visible} part of a scene well, but their training never asks about the rest.
We study \emph{amortized completion}: from $k$ posed RGB frames, answer whether any 3D point is surface, including points no frame saw.
We start with a small encoder that combines views using only their camera poses.
Trained to predict unseen views, it locates objects better than raw features with poses when views are few, but its errors stay large, because a pose does not say how far away things are.
This motivates our main model, which distils depth from a frozen LiDAR autoencoder, turns each patch into an uncertain 3D point,
and lets patches of different views attend to each other when they may be the same place.
We train it with questions that can be inferred from the given frames, and a teacher that sees the answers.
On held-out ARKitScenes rooms, this training pipeline lifts the VGGT, CUT3R and Point3R architectures from 0.17--0.23 to 0.56 F1 on unseen surface, in every room.
Inside the pipeline, our attention recovers more hidden surface than the VGGT and CUT3R mixers, at a cost linear in $k$.
\\
Code: \url{https://github.com/SanjeevM2004/scene-views-that-matter.git}
\end{abstract}

\section{Introduction}
\label{sec:intro}

\begin{figure*}[t]
\centering
\includegraphics[width=\textwidth]{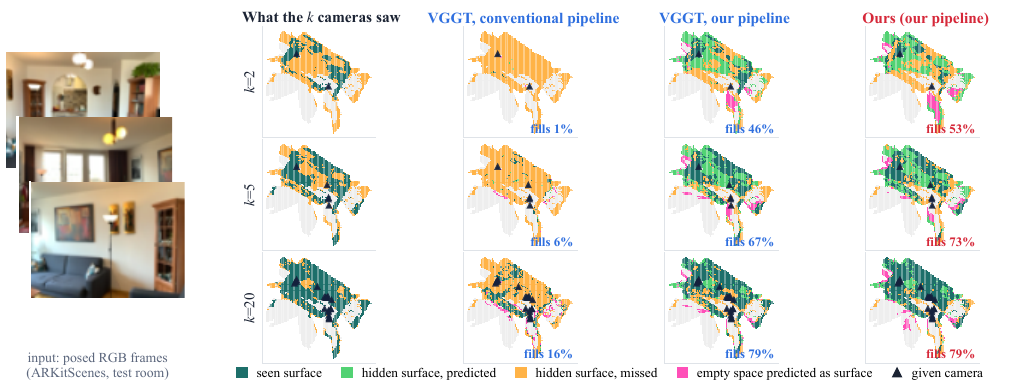}
\caption{\textbf{One held-out test room seen from above, as frames are added} ($k=2,5,20$; floor and ceiling removed; each square is a 10\,cm column).
Left: what the $k$ cameras saw. The VGGT architecture trained with its conventional pipeline rebuilds the visible surface but leaves hidden surface empty (orange).
The \emph{same} architecture trained with our pipeline fills it in (green). Our full model fills the most.
``fills'' = share of the surface no given frame saw that is predicted as surface. Pink: empty space predicted as surface.}
\label{fig:teaser}
\end{figure*}

Building a 3D representation of a scene from a handful of images is a basic problem of computer vision~\cite{schonberger2016colmap,mildenhall2020nerf,wang2024dust3r}.
But indoor robots, AR headsets and egocentric assistants rarely get a full scan of a room.
They see it through a few frames, and must still reason about all of it: where the free space is, and what the shelf half-hidden behind a door looks like.
We ask a simple question: given $k$ posed RGB frames of a room, can a model represent the space that \emph{no frame saw}?
We call this \emph{amortized completion}. ``Amortized'' means that the model learns to complete once, over many training rooms, and then does it in one forward pass,
instead of optimising per scene~\cite{mildenhall2020nerf}.

\paragraph{Where current models stop.}
Classical pipelines recover cameras~\cite{schonberger2016colmap}, estimate depth~\cite{yao2018mvsnet} and fuse it into a volume~\cite{curless1996volumetric,newcombe2011kinectfusion};
learned ones regress the volume from posed images~\cite{murez2020atlas,sun2021neuralrecon,sayed2022simplerecon}.
A newer family, the 3D foundation models, predicts point maps straight from images.
DUSt3R does so for image pairs~\cite{wang2024dust3r}, and MASt3R adds matching~\cite{leroy2024mast3r}.
VGGT alternates attention within each frame and across all frames~\cite{wang2025vggt}, and Fast3R also reads all frames jointly~\cite{yang2025fast3r}.
Streaming models read frames one by one into a memory: a spatial memory in Spann3R~\cite{wang2025spann3r}, a persistent state in CUT3R~\cite{wang2025cut3r}, and 3D pointers in Point3R~\cite{wu2025point3r}.
These models are very good at what they are trained for, which is to reconstruct what the input frames \emph{see}.
Other models can answer queries anywhere~\cite{mescheder2019occupancy,yu2021pixelnerf,eslami2018gqn}, or complete a scene from a single depth map or image~\cite{song2017sscnet,cao2022monoscene,wimbauer2023behind},
but they do not address a whole room seen in a few frames.

\paragraph{What makes completion hard.}
Four problems stand in the way.
\emph{(i) Most of the hidden space cannot be known.} A space no frame saw gives no direct evidence~\cite{kutulakos2000carving}. A model asked to predict all of it learns to guess an average room, and single-view completion indeed blurs far-away structure~\cite{song2017sscnet,wimbauer2023behind}.
\emph{(ii) Training objectives look only at visible points.} Point-map losses sum over the pixels of the given frames~\cite{wang2024dust3r,wang2025vggt,wang2025cut3r}, so hidden space gets no gradient. CUT3R can read its state for an unseen view, but this is not trained or scored as completion of a whole room.
\emph{(iii) RGB does not give depth.} Monocular depth is ambiguous in scale~\cite{eigen2014depth}, and RGB-only depth networks need very large training sets~\cite{ranftl2022midas,yang2024depthanything}. A depth sensor is accurate but absent at test time, so it can only guide training~\cite{vapnik2009lupi,lopezpaz2016unifying}.
\emph{(iv) Mixing views is expensive or lossy.} Global attention over $k$ frames of $G$ patches costs $O((kG)^2)$~\cite{vaswani2017attention,wang2025vggt}. A fixed state~\cite{wang2025cut3r} or a pointer memory~\cite{wu2025point3r} trades accuracy or memory for speed. Sparse attention usually follows a fixed pattern~\cite{child2019sparse} or hashing~\cite{kitaev2020reformer}, not 3D geometry.

\paragraph{From poses to depth.}
If hidden space can only be inferred from several views together, the first question is how to combine them.
We begin with the simplest cue, the camera pose.
In \cref{sec:unseen}, a small encoder sees a few posed views and learns only to predict what \emph{other} cameras would see.
It never gets an object label, yet with few views it counts and locates objects better than the raw features it starts from.
So views can be combined through their poses, and asking about unseen views teaches a model about unseen space.
But a pose only fixes the ray of each patch, not where on that ray the patch lies. The location errors of this encoder stay above a metre.
Depth is the missing piece: it turns every patch into a 3D point, so two views can meet exactly where they look at the same place.

\paragraph{What we propose.}
Our main model follows this path from pose to depth, and answers the four problems above.
For (iii), it learns depth from RGB by matching the latent code of a frozen LiDAR autoencoder~\cite{romero2015fitnets,gupta2016crossmodal}.
For (iv), each patch becomes a 3D Gaussian, and attends only to patches of other views that may be the same 3D place.
For (i) and (ii), we change the questions asked in training. We ask about seen space and \emph{near-hidden} space, which lies close to what the frames saw, and never about far-hidden space.
A BYOL teacher~\cite{grill2020byol,tarvainen2017meanteacher} gets the extra frames that look at the asked points, so that the answers it gives are informed and the target can be reached.
Self-supervised methods with such a teacher usually match two views of the \emph{same} content~\cite{grill2020byol,he2020moco,caron2021dino}; we match a student that does not see a point to a teacher that does.
Distilled depth has helped 3D detection~\cite{chong2022monodistill,chen2023bevdistill}; we use it to decide which views should talk to each other.
In short, we contribute:
\begin{itemize}
\item \textbf{A study of pose-based fusion} (\cref{sec:unseen}). An encoder trained only to predict unseen views makes four views worth 4.6 to 6.4 pose-aware raw views, and shows where pose alone falls short.
\item \textbf{A training pipeline} (\cref{sec:pipeline}). \emph{Claim 1}: it raises unseen-surface F1 and held-out-view AUC for the VGGT, CUT3R and Point3R architectures in every test room, even when the conventional models get the true cameras.
\item \textbf{Geometry-prior attention} (\cref{sec:arch}). \emph{Claim 2}: with everything else fixed, it recovers more hidden surface than the VGGT and CUT3R mixers and has a higher F1 than the CUT3R mixer, at a cost linear in $k$. It does not improve the ranking of held-out views.
\end{itemize}

\section{A first step: combining views through pose}
\label{sec:unseen}

\begin{figure*}[t]
\centering
\input{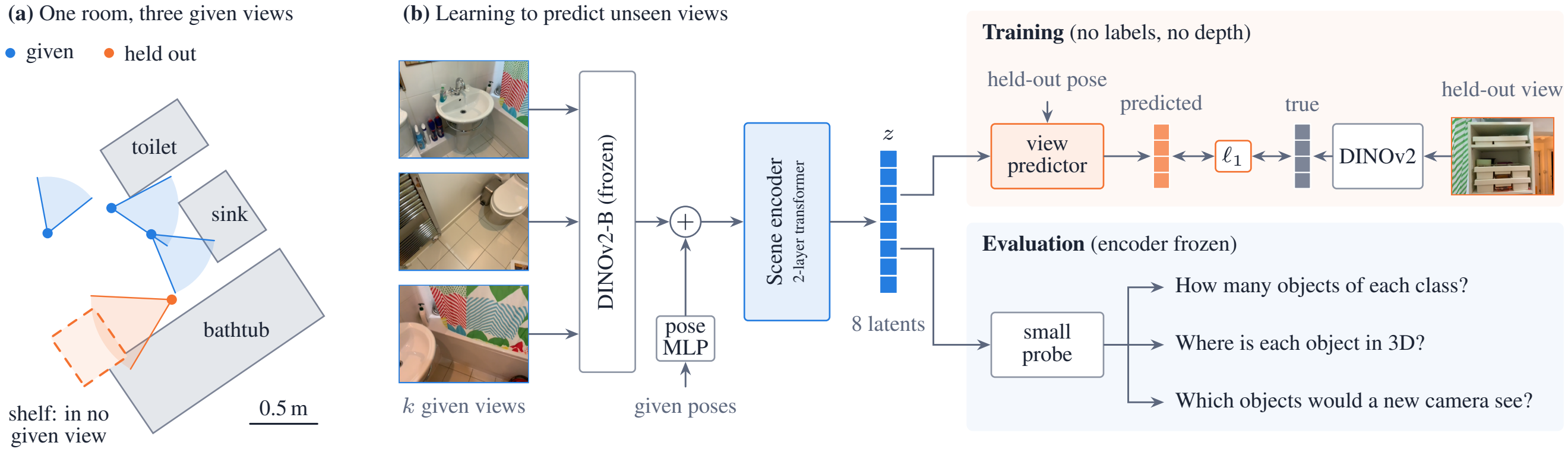}\vspace{-8pt}
\caption{\textbf{Combining views through pose, by predicting unseen views.}
(a) An ARKitScenes validation room from above, drawn to scale from its 3D boxes and camera trajectory. The three given views (blue) do not contain the shelf; a held-out view (orange) does.
(b) The encoder compresses $k$ posed views into eight latents $z$. Its only training signal is to predict the DINOv2 feature of held-out views of the same room from their camera poses.
It is then frozen, and small probes read object counts, object locations and new-view visibility from $z$.}
\label{fig:uvmethod}
\end{figure*}

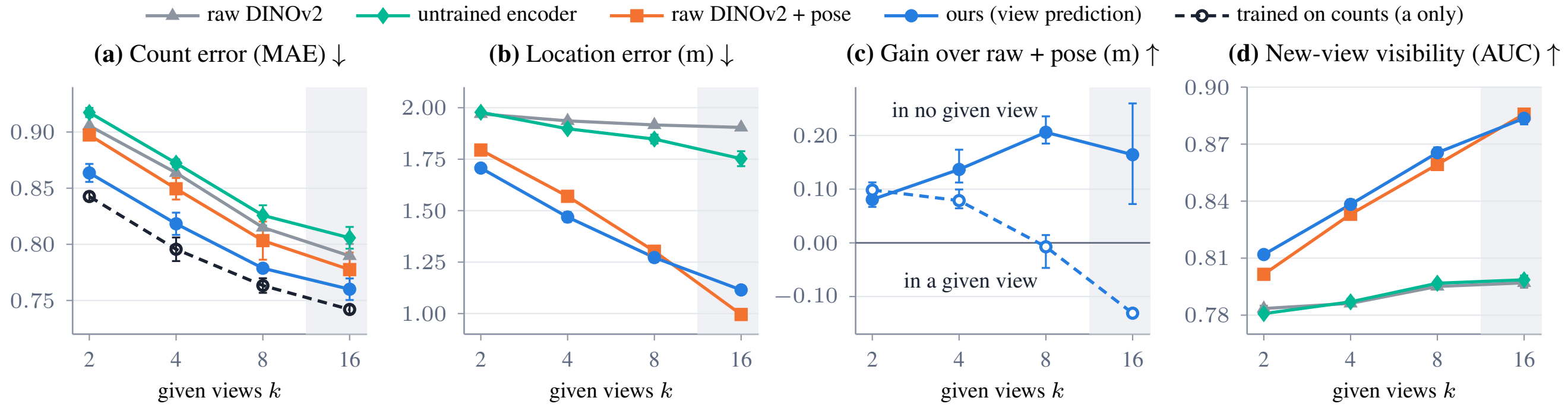
\begin{figure*}[t]
\centering
\pgfplotsset{uvaxis/.style={scale only axis,width=3.28cm,height=2.75cm,
  xmode=log,log basis x=2,xmin=1.75,xmax=18.4,xtick={2,4,8,16},xticklabels={2,4,8,16},minor tick style={draw=none},
  xlabel={given views $k$},xlabel style={yshift=2pt},
  axis lines=left,axis line style={uvsoft!70,line width=.5pt,-},tick style={uvsoft!70,line width=.4pt},major tick length=2pt,tick align=outside,
  ymajorgrids,grid style={uvgrid,line width=.4pt},axis on top=false,
  tick label style={font=\scriptsize,text=uvsoft},label style={font=\scriptsize},
  title style={font=\footnotesize,yshift=-3pt},
  y tick label style={/pgf/number format/fixed,/pgf/number format/fixed zerofill,/pgf/number format/precision=2},
  every axis plot/.append style={line width=1pt,mark size=1.6pt,error bars/y dir=both,error bars/y explicit,
    error bars/error bar style={line width=.6pt,solid},error bars/error mark options={rotate=90,mark size=1.3pt,line width=.6pt}}}}
\tikzset{uvO/.style={uvours,mark=*},uvP/.style={uvpose,mark=square*,mark options={solid}},
  uvR/.style={uvgray,mark=triangle*,mark options={solid}},uvU/.style={uvuntr,mark=diamond*,mark options={solid,scale=1.2}},
  uvS/.style={uvink,densely dashed,mark=o,mark options={solid}}}
\newcommand{\uvood}{\fill[uvgrid,opacity=.55] ({axis cs:11.3,0}|-{rel axis cs:0,0}) rectangle (rel axis cs:1,1);}
\begin{tikzpicture}
\begin{groupplot}[group style={group size=4 by 1,horizontal sep=1.08cm},uvaxis]
\nextgroupplot[title={\textbf{(a)} Count error (MAE) $\downarrow$},ymin=.72,ymax=.94,ytick={.75,.80,.85,.90},
  legend to name=uvlegend,legend columns=5,legend style={draw=none,font=\scriptsize,/tikz/every even column/.append style={column sep=8pt}},legend cell align=left]
\uvood
\addplot[uvR] coordinates {(2,.9056)+-(0,.0085) (4,.8637)+-(0,.0046) (8,.8150)+-(0,.0082) (16,.7897)+-(0,.0106)}; \addlegendentry{raw DINOv2}
\addplot[uvU] coordinates {(2,.9174)+-(0,.0041) (4,.8723)+-(0,.0034) (8,.8258)+-(0,.0090) (16,.8058)+-(0,.0097)}; \addlegendentry{untrained encoder}
\addplot[uvP] coordinates {(2,.8974)+-(0,.0049) (4,.8495)+-(0,.0096) (8,.8033)+-(0,.0170) (16,.7775)+-(0,.0152)}; \addlegendentry{raw DINOv2 + pose}
\addplot[uvO] coordinates {(2,.8636)+-(0,.0080) (4,.8183)+-(0,.0099) (8,.7787)+-(0,.0012) (16,.7600)+-(0,.0096)}; \addlegendentry{ours (view prediction)}
\addplot[uvS] coordinates {(2,.8426)+-(0,.0040) (4,.7956)+-(0,.0105) (8,.7633)+-(0,.0065) (16,.7420)+-(0,.0038)}; \addlegendentry{trained on counts (a only)}
\nextgroupplot[title={\textbf{(b)} Location error (m) $\downarrow$},ymin=.9,ymax=2.1,ytick={1.0,1.25,1.5,1.75,2.0}]
\uvood
\addplot[uvR] coordinates {(2,1.9701)+-(0,.0028) (4,1.9362)+-(0,.0064) (8,1.9164)+-(0,.0025) (16,1.9043)+-(0,.0019)};
\addplot[uvU] coordinates {(2,1.9778)+-(0,.0069) (4,1.8978)+-(0,.0053) (8,1.8477)+-(0,.0218) (16,1.7524)+-(0,.0364)};
\addplot[uvP] coordinates {(2,1.7945)+-(0,.0068) (4,1.5697)+-(0,.0211) (8,1.3029)+-(0,.0132) (16,.9955)+-(0,.0117)};
\addplot[uvO] coordinates {(2,1.7068)+-(0,.0087) (4,1.4688)+-(0,.0240) (8,1.2721)+-(0,.0225) (16,1.1148)+-(0,.0058)};
\nextgroupplot[title={\textbf{(c)} Gain over raw + pose (m) $\uparrow$},ymin=-.17,ymax=.29,ytick={-.1,0,.1,.2}]
\uvood
\draw[uvsoft,line width=.5pt] ({axis cs:1.75,0}) -- ({axis cs:18.4,0});
\addplot[uvours,mark=*] coordinates {(2,.0807)+=(0,.0122)-=(0,.0137) (4,.1367)+=(0,.0368)-=(0,.0243) (8,.2059)+=(0,.0297)-=(0,.0210) (16,.1642)+=(0,.0955)-=(0,.0919)};
\addplot[uvours,densely dashed,mark=*,mark options={solid,fill=white}] coordinates {(2,.0984)+=(0,.0142)-=(0,.0091) (4,.0787)+=(0,.0207)-=(0,.0144) (8,-.0073)+=(0,.0218)-=(0,.0394) (16,-.1310)+=(0,.0036)-=(0,.0056)};
\node[font=\scriptsize,anchor=south,text=uvink] at (axis cs:4.2,.205) {in no given view};
\node[font=\scriptsize,anchor=north,text=uvink] at (axis cs:4.4,-.035) {in a given view};
\nextgroupplot[title={\textbf{(d)} New-view visibility (AUC) $\uparrow$},ymin=.77,ymax=.90,ytick={.78,.81,.84,.87,.90}]
\uvood
\addplot[uvR] coordinates {(2,.7835)+-(0,.0015) (4,.7862)+-(0,.0013) (8,.7951)+-(0,.0005) (16,.7970)+-(0,.0026)};
\addplot[uvU] coordinates {(2,.7808)+-(0,.0007) (4,.7870)+-(0,.0016) (8,.7968)+-(0,.0008) (16,.7986)+-(0,.0023)};
\addplot[uvP] coordinates {(2,.8015)+-(0,.0027) (4,.8331)+-(0,.0017) (8,.8593)+-(0,.0027) (16,.8858)+-(0,.0029)};
\addplot[uvO] coordinates {(2,.8119)+-(0,.0019) (4,.8383)+-(0,.0025) (8,.8655)+-(0,.0028) (16,.8836)+-(0,.0032)};
\end{groupplot}
\node[anchor=south] at ($(group c1r1.north west)!.5!(group c4r1.north east)+(0,.42cm)$) {\pgfplotslegendfromname{uvlegend}};
\end{tikzpicture}\vspace{-8pt}
\caption{\textbf{What the frozen scene code knows about objects} (549 validation scans, three seeds).
(a) Counting. (b) 3D object location. (c) Reduction in location error relative to raw DINOv2 + pose, for objects inside at least one given view and objects inside none. (d) Visibility from a new camera.
Error bars: $\pm1$ s.d.\ over seeds in (a), (b) and (d), range over seeds in (c).
Shaded: $k{=}16$ lies outside the encoder's training range ($k\le8$).}
\label{fig:uvresults}
\end{figure*}

Before building a full completion model, we test its basic premise in a small setting.
A full model has many parts, and if it worked we would not know why. Here there is one part to test:
can views be combined using only their poses, and does asking about unseen views teach a model about unseen space?
Sparse views share little: over 100 validation scans, 84.5\% of the valid depth pixels of a held-out view show surface that four given views did not observe.

\paragraph{Model.}
Each of the $k$ given frames becomes one frozen DINOv2-B class token~\cite{oquab2024dinov2}, plus an MLP code of its camera pose (position and 6D rotation~\cite{zhou2019continuity}).
Two self-attention blocks mix these tokens with eight learned latents, and we keep only the latents as the scene code $z\in\R^{8\times768}$ (\cref{fig:uvmethod}b).
A predictor then receives the pose of a held-out camera, reads $z$ by cross-attention, and predicts the DINOv2 token of that view.
It never sees the given views themselves, so all it knows about the room must pass through $z$. This pushes $z$ to describe the room rather than the individual frames.
The design follows SRT~\cite{sajjadi2022srt} and GQN~\cite{eslami2018gqn}, but predicts frozen features instead of pixels~\cite{wei2022maskfeat}.
No object label and no depth is used. We train on the ARKitScenes training scans with 2 to 8 given views (settings in \cref{app:uv}).

\paragraph{Test.}
If $z$ really describes the room, it should also know what is in it, although training never mentioned objects.
We freeze the encoder and fit the same small probes to every representation, for 17 object classes on 549 validation scans:
\emph{counting} the instances of each class, \emph{locating} the 3D centre of objects that are the only one of their class, and telling which classes a \emph{new camera} would see.
The baseline that matters most is raw DINOv2 tokens plus a learned pose code. It has the same inputs as our encoder, so a gain over it cannot come from merely knowing where the cameras are.

\begin{table}[t]
\centering
\caption{\textbf{What view prediction is worth in views.} Number of views at which raw DINOv2 + pose matches our encoder at $k$, interpolated linearly in $\log_2 k$ on the seed-mean curves. Brackets: range over seeds.}
\label{tab:uvviews}
\setlength{\tabcolsep}{5pt}
\small
\begin{tabular}{l cc}
\toprule
& ours, $k{=}2$ & ours, $k{=}4$ \\
\midrule
Counting & 3.3 {\scriptsize[2.7, 4.0]} & 6.4 {\scriptsize[5.5, 7.7]} \\
Location & 2.6 {\scriptsize[2.5, 2.7]} & 5.2 {\scriptsize[4.9, 5.5]} \\
New-view visibility & 2.5 {\scriptsize[2.4, 2.6]} & 4.6 {\scriptsize[4.4, 4.9]} \\
\bottomrule
\end{tabular}
\end{table}

\paragraph{Pose helps, and predicting unseen views helps more.}
Adding poses to raw tokens lowers the error on every task (\cref{fig:uvresults}). At $k{=}4$, location error falls from 1.94 to 1.57\,m.
Our encoder improves on this again at $k{=}2$ and $k{=}4$, on all three tasks and in every seed: at $k{=}4$ by 0.031 in count error, 0.10\,m in location and 0.005 in AUC.
\Cref{tab:uvviews} restates these gains in views: four views through our encoder are worth about 6.4 pose-aware raw views for counting, 5.2 for location and 4.6 for visibility.
The same encoder with random weights is far behind on location and visibility, so the gain comes from the training objective and not from the architecture.

\paragraph{The gain lasts longest where no camera looked.}
For objects inside a given view, the advantage in location is gone by $k{=}8$ (\cref{fig:uvresults}c).
For objects inside \emph{no} given view, it persists at every $k$, by 0.08 to 0.21\,m.
This is exactly the behaviour the objective asks for: a model learns about hidden space when its training asks about hidden space. We build our training pipeline on this lesson.

\paragraph{What pose cannot do.}
The location error is still 1.47\,m at $k{=}4$.
One token per image does not say where in the image an object is, and a pose gives only the direction of a ray, not the distance along it.
At $k{=}16$, outside the training range, raw tokens with pose even locate objects better (1.00 vs.\ 1.11\,m).
To place things in a room, a model needs tokens for each patch and a depth for each token. This is what we add next.

\section{Adding depth: the completion model}
\label{sec:method}

\begin{figure*}[t]
\centering
\includegraphics[width=0.97\textwidth]{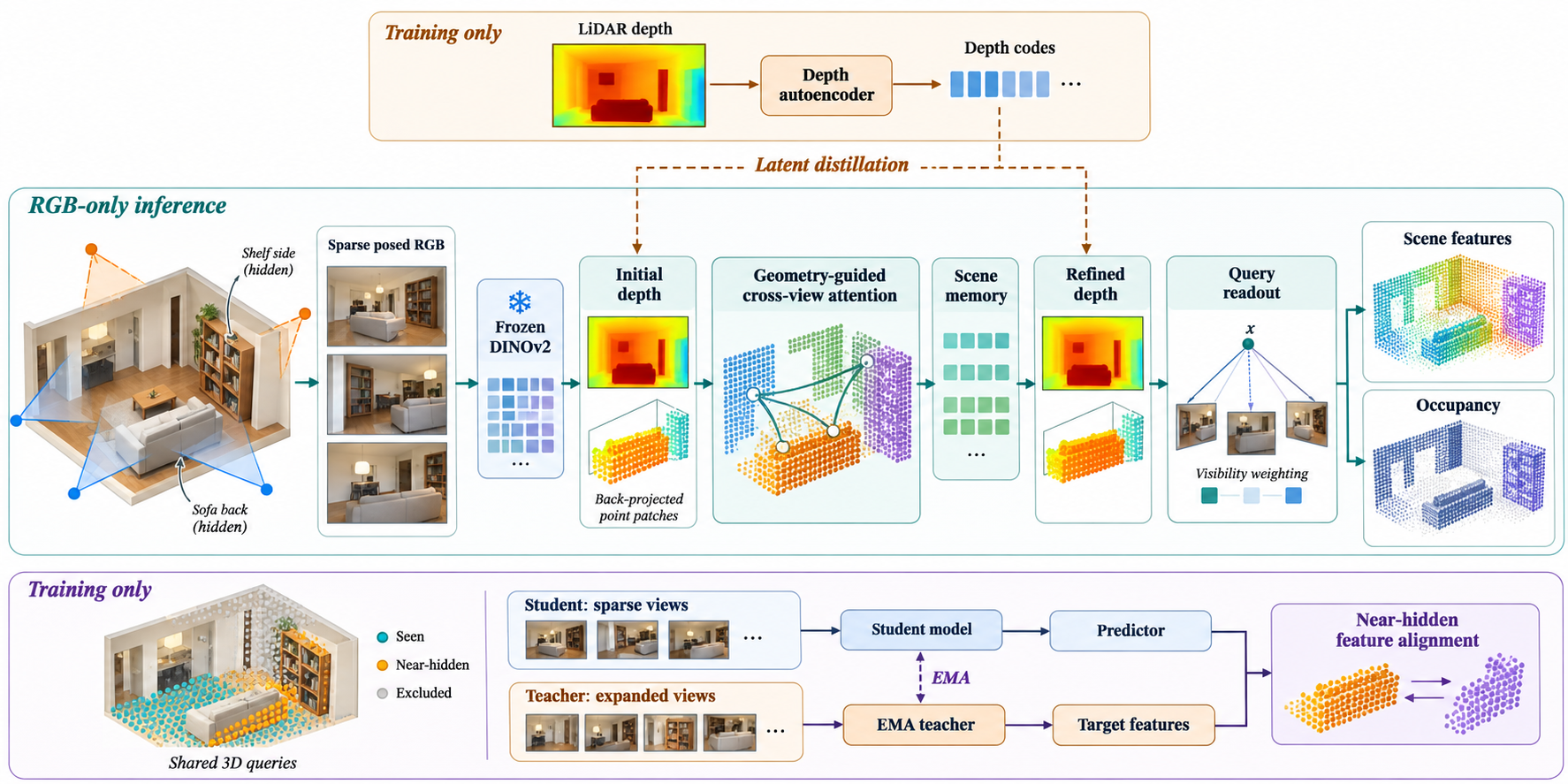}
\caption{\textbf{Geometry-guided scene completion from sparse RGB views.}
Given a few posed images, our model extracts DINOv2 features, estimates
depth, and establishes spatial correspondences through geometry-guided
cross-view attention. A shared scene memory integrates complementary
observations to refine depth and predict scene features and occupancy
at arbitrary 3D query points.
During training, LiDAR-derived latent distillation provides geometric
supervision, while an EMA teacher with expanded viewpoints guides
feature prediction at seen and near-hidden locations.
At inference, the model relies exclusively on sparse posed RGB images.}
\label{fig:arch}
\end{figure*}

The pose study leaves us with two needs: tokens that say \emph{where} in the image something is, and a depth that says \emph{how far}.
Our completion model has both (\cref{fig:arch}).

\paragraph{Problem.}
A room comes with frames $I_1,\dots,I_k$, camera-to-world poses $(R_i,C_i)$ and intrinsics.
For any $x\in\R^3$, the model must answer whether $x$ is surface or empty.
At test time it sees only RGB and poses; LiDAR is used only in training.
Not all hidden space is equally hard, so we split it by how much the frames can tell us.
A 10\,cm voxel is \emph{seen} if some given frame observes it, with an occlusion test against the mesh.
It is \emph{near-hidden} if it is not seen but lies within
$\rho=\mathrm{clip}(0.1\cdot\text{room diagonal},\,0.6,\,1.5)$\,m of the seen surface. Otherwise it is \emph{far-hidden}.
The back of a half-seen shelf is near-hidden; the room behind a closed door is far-hidden.

\subsection{Architecture}
\label{sec:arch}

\paragraph{Image stream.}
A frozen DINOv2-S~\cite{oquab2024dinov2,dosovitskiy2021vit} encodes each frame into $G=14\times18$ patch tokens $t_i$.
In the pose study, adding the camera to raw tokens already lowered the error on every task. We do the same here, but now per patch: $s_i=Wt_i+\phi(\mathrm{ray}_i)$.
So each token knows what it shows and in which direction it looks.

\paragraph{Depth from a frozen autoencoder.}
The distance along that direction must come from RGB, since there is no sensor at test time. We therefore let a LiDAR model teach the RGB model.
Before the main training, an encoder $E^*$ (two transformer blocks on the DINOv2 grid) maps LiDAR depth to a code $z^*\in\R^{64}$ per patch,
and a decoder $D^*$ maps the code to 32 log-spaced depth bins (0.25--8\,m).
The loss is the cross-entropy to the patch's depth histogram plus a variance term that keeps the code from shrinking~\cite{bardes2022vicreg}.
Both are then frozen, so the target cannot collapse with the student.
The autoencoder reconstructs depth with abs-rel 0.018 on a held-out room, so little is lost in the code.

\paragraph{From patches to 3D Gaussians.}
A head predicts a code $\hat z_i=h_0(s_i)$ from RGB, and the shared frozen decoder turns it into a depth distribution $p_i(d)=\mathrm{softmax}(D^*(\hat z_i))$. From it we take
\begin{equation}
\mu_i=\E_{p_i}[\log d],\quad \bp_i=C+e^{\mu_i}r_i,\quad \sigma_i=e^{\mu_i}\,\mathrm{std}_{p_i}[\log d],
\end{equation}
where $r_i$ is the patch ray. Each patch is now a Gaussian $\mathcal N(\bp_i,\sigma_i^2 I)$ whose spread is the model's own depth uncertainty~\cite{kendall2017uncertainty}.
This is the step the pose study asks for: the pose fixes the ray, and depth fixes the place on it.

\paragraph{Geometry-prior cross-view attention.}
With every patch placed in 3D, views no longer have to be compared patch by patch across all frames. It is enough to compare patches that may show the same place.
Space is cut into 30\,cm cells, using two grids shifted by half a cell.
Patch $i$ attends only to patches $j$ of \emph{other} views whose $\bp_j$ falls in the same cell, at most $m=16$ per grid.
Per head, the logit is
\begin{align}
\ell_{ij}&=\frac{q_i^\top k_j}{\sqrt d}+\beta\log P_{ij},\\
\log P_{ij}&=-\frac{\lVert\bp_i-\bp_j\rVert^2}{2\Sigma_{ij}}-\tfrac12\log\Sigma_{ij},\quad \Sigma_{ij}=\sigma_i^2+\sigma_j^2+c^2,
\end{align}
with $c=5$\,cm and $\beta$ learned per head.
The first term asks whether two patches look alike. The second asks whether they can be the same 3D place:
up to constants, $P_{ij}$ is the overlap of the two Gaussians~\cite{petersen2012matrix},
and its log-det term stops uncertain depth from producing confident matches.
With $\beta=0$ this is plain attention, so the model is free to ignore the prior.
It does not: after training, $\beta$ lies in $[0.63,0.76]$ and is positive in all 16 heads.
No correspondence labels are needed, since the predicted depth decides which patches meet.
Two such blocks are used, at a cost of $O(kGm)$ instead of $O((kG)^2)$. The cell restriction is a design choice and not a lossless approximation: at $k{=}10$, the kept neighbours would receive 6--7\% of the mass of global attention, but this is 60$\times$ more than a random set of the same size (\cref{app:train}).

\paragraph{Scene memory.}
Local attention links patches that meet, but a room also has a global layout, and some patches meet no other view. A small memory covers both.
A geometry code $g_i=\psi(\hat z_i)+\gamma(\bp_i)$, with $\gamma$ a Fourier code~\cite{tancik2020fourier}, is fused with the image stream as $h_i=W_f[s_i;g_i]$.
As in Perceiver~\cite{jaegle2021perceiver}, 128 learned latents read all $h_i$, pass through three self-attention blocks, and write a context $o_i$ back to every patch.
This gives feature maps $\mathrm{maps}_v=t_v+\mathrm{out}(o)$, and a refined depth $p'_v(d)$, decoded by the same $D^*$ from $\hat z'_i=h([h_i;o_i])$.

\paragraph{Querying any point.}
A point $x$ is projected into each view $v$ at depth $z_v(x)$, and the view is weighted by a soft z-buffer,
$w_v(x)=\sum_b p'_v(b)\exp(-(\log d_b-\log z_v(x))^2/2\Delta^2)+0.05$, with $\Delta$ one log-bin step.
The point feature is the $w$-weighted mean of the maps, plus a memory query $u(x)$ gated by the number $n_x$ of views that contain $x$, so the memory can fill in where few views looked.
Ray carving~\cite{kutulakos2000carving,curless1996volumetric} on $p'_v$ adds surface and free-space evidence $(S,F)$, and an MLP on $[S,F,\log(1{+}n_x),q(x)]$ predicts occupancy.

\subsection{Training pipeline}
\label{sec:pipeline}

The architecture can now place patches in 3D, but nothing yet makes it think about space it cannot see.
Trained like the models of \cref{sec:intro}, it would learn to rebuild the visible part and stop there.
We therefore change which points we ask about, and who gives the answer. \cref{alg:train} in the appendix lists one full training step.

\paragraph{Near-hidden questions.}
Each training item draws $k$ log-uniformly from $[1,20]$ and picks the student frames $S$ from the room's 100-frame pool.
We then sample 1024 points, balanced over four groups: seen surface, seen free space, near-hidden surface and near-hidden free space.
Free points are included so that ``near and unseen'' never simply means ``occupied''.
Far-hidden voxels are never asked, because the frames say almost nothing about them, and asking would only reward a good guess.

\paragraph{A teacher that sees the answer.}
Occupancy labels say whether a point is filled, but not what is there. For that, the student learns to match the features of a teacher that has seen the point.
The teacher frames $T$ are $S$ plus a greedy cover~\cite{nemhauser1978submodular,feige1998setcover} of the asked near-hidden voxels:
we keep adding the pool frame that sees the most uncovered voxels, until 95\% are covered or 32 frames have been added.
So the teacher sees what the student lacks nearby, and is not simply handed all 100 frames, as it was in our first pipeline (\cref{sec:ablation}).
On average $T$ has 34 frames; the 32-frame cap stops the cover early in 55\% of draws. 
In one training room with $k{=}3$, for example, $T$ has 24 frames, covers 95.5\% of the 3{,}454 near-hidden voxels, and ignores the 2{,}013 far-hidden ones (\cref{app:byol}).

\paragraph{Losses.}
The student $\theta$ runs on $S$. The teacher is an EMA copy $\bar\theta$~\cite{grill2020byol} that runs on $T$ without gradient.
Both read features at the same points, and
\begin{equation}
\mathcal L=\mathcal L_{\text{depth}}+\mathcal L_{\text{occ}}+\mathcal L_{\text{BYOL}}+10\,\mathcal L_{\text{keep}}.
\end{equation}
$\mathcal L_{\text{depth}}$ is the mean of $1-\cos(\hat z,z^*)$ and $1-\cos(\hat z',z^*)$ on patches with valid LiDAR.
$\mathcal L_{\text{occ}}$ is a binary cross-entropy on the asked points.
$\mathcal L_{\text{BYOL}}=2-2\cos(q(f_S(x)),\bar f_T(x))$, with an MLP predictor $q$.
$\mathcal L_{\text{keep}}=\lVert\mathrm{maps}-t\rVert^2/\lVert t\rVert^2$ keeps the maps close to DINOv2.

\paragraph{Why near-hidden?}
A standard decomposition shows what the student can learn.
\begin{proposition}\label{prop:byol}
Let $a$ and $b$ be the normalised $q(f_S(x))$ and $\bar f_T(x)$, so that $\mathcal L_{\text{BYOL}}=\lVert a-b\rVert^2$. For any student,
\begin{equation}
\E\lVert a-b\rVert^2=\E\lVert a-\E[b\mid S,x]\rVert^2+\E\,\mathrm{tr}\,\mathrm{Cov}(b\mid S,x).
\end{equation}
\end{proposition}
The student can only reduce the first term (proof in \cref{app:train}). Its best answer is the average teacher feature given what $S$ shows.
For a far-hidden $x$, $S$ shows almost nothing, so that average is a generic room and the noise term dominates.
Staying within $\rho$ keeps the questions whose answer depends on $S$. The teacher must see $x$ too, or its target is itself a guess.

\paragraph{Why distil a code rather than regress depth?}
Because matching the code also controls the depth loss.
\begin{proposition}[Code distillation bounds the depth loss]\label{prop:code}
If $D^*$ is $L$-Lipschitz from $\ell_2$ to $\ell_\infty$, then for any target histogram $h$,
$\mathrm{CE}(h,\mathrm{softmax}D^*(\hat z))\le\mathrm{CE}(h,\mathrm{softmax}D^*(z^*))+2L\lVert\hat z-z^*\rVert$.
If $\lVert\hat z\rVert=\lVert z^*\rVert=r$, then $\lVert\hat z-z^*\rVert^2=2r^2(1-\cos(\hat z,z^*))$.
\end{proposition}
When the norms match, raising the cosine therefore lowers an upper bound on the depth loss, and the slack is the autoencoder's own error (proof in \cref{app:train}).
The code also carries context, because $E^*$ sees neighbouring patches, which a per-patch histogram target cannot express.

\paragraph{Training.}
We train for 4{,}500 steps with batches of 8 rooms and AdamW~\cite{loshchilov2019adamw} on one RTX 4060 (8\,GB).
Only RGB and poses enter the student; LiDAR is used for the depth target and mesh labels for the occupancy target. \Cref{app:train} gives all settings.

\section{Experiments}
\label{sec:exp}

We test the two claims in turn: does the pipeline teach completion to \emph{any} architecture, and, once it does, does the way views are mixed still matter?
We then ask whether the gains reach depth and objects, and retrace the steps that led to the final model.

\subsection{Setup}
\label{sec:data}

\paragraph{Data.}
ARKitScenes~\cite{baruch2021arkitscenes} has 5{,}047 videos with LiDAR depth, meshes and 3D boxes.
We use one video per physical space and split by space: 200 training rooms, 20 held-out test rooms, and 15 further rooms never used during development (``new'').
Each room has a pool of 100 frames chosen greedily for coverage, which sees 97\% of what the full video sees (\cref{app:data}).
Voxels are 10\,cm and labelled surface or free from the mesh.

\paragraph{Baselines.}
\emph{Conventional pipeline}: we re-implement VGGT, CUT3R and Point3R with their own designs and losses (\cref{app:sota}).
They get the $k$ frames without poses, and no occupancy loss, teacher or depth autoencoder.
We read their points out with their own cameras (\emph{own}) and with the true cameras (\emph{true}).
\emph{Our pipeline}: the \emph{controlled mixers} are identical to our model in everything except the cross-view mixer, which is VGGT-style global attention, a CUT3R-style state or a Point3R-style pointer memory.
Any gap between them comes from the mixer alone.
All models share the frozen DINOv2-S, the 200 rooms and the 4{,}500 steps.
\emph{Control}: a probe that reads only position and camera layout, with no image features~\cite{hewitt2019control}.

\paragraph{Protocols and metrics.}
Every learned representation is read by the same probe recipe~\cite{alain2016probes,elbanani2024probe3d}, fitted on 64 training rooms, with 16 more for early stopping and for tuning the decision threshold, and never on test rooms.
\emph{Protocol A} gives the first $k$ pool frames and scores all voxels that no given frame saw. We report F1, \emph{fill} (recall of hidden surface) and precision.
\emph{Protocol B} gives $k$ random frames (5 seeds per room) and scores what held-out test frames see and the given frames did not, with ROC-AUC~\cite{fawcett2006roc}, which needs no threshold.
The test frames lie at least 2\,s from every given frame and overlap them by at least 30\%.
Conventional models output points, so we voxelise them.

\paragraph{Decision rule.}
We compare models room by room and average the difference over $k$ unless we name one $k$.
An effect is \emph{supported} if the bootstrap 95\% CI over rooms~\cite{efron1979bootstrap} excludes 0,
and \emph{robust} if a one-sided sign test~\cite{dixon1946sign} also gives $p<0.05$ after a Holm correction over the three architectures~\cite{holm1979simple}.

\begin{table*}[t]
\centering
\caption{\textbf{Main results on held-out test rooms.} Mean{\tiny$\pm$std} over rooms. \emph{Protocol A}: greedy first-$k$ frames,
scored on all surface no given frame saw (20 test rooms; seen surface share at $k{=}1/3/10/20$: 0.14 / 0.32 / 0.60 / 0.77).
\emph{Protocol B}: $k$ random frames (5 seeds per room), scored on what held-out test frames see and the given frames did not,
threshold-free ROC-AUC (chance $=0.5$); 20 test rooms and 15 further unseen rooms. Bold: best within our pipeline.
``own''/``true'': the conventional models are read out with their own predicted cameras or with the true cameras (VGGT: + true scale).
VGGT with its own cameras needs $k\ge2$. Conventional models output points, not probabilities, so their AUC is computed from a binary prediction.}
\label{tab:main}
\setlength{\tabcolsep}{3.2pt}
\resizebox{\textwidth}{!}{%
\begin{tabular}{ll cccc cc ccc c}
\toprule
& & \multicolumn{6}{c}{Protocol A: unseen surface (threshold tuned on validation rooms)} & \multicolumn{4}{c}{Protocol B: held-out views, AUC $\uparrow$} \\
\cmidrule(lr){3-8} \cmidrule(lr){9-12}
& & \multicolumn{4}{c}{F1 $\uparrow$} & Fill $\uparrow$ & Prec. $\uparrow$ & \multicolumn{3}{c}{test rooms} & new rooms \\
\cmidrule(lr){3-6} \cmidrule(lr){9-11}
Architecture & Cams & $k{=}1$ & $k{=}3$ & $k{=}10$ & $k{=}20$ & $k{=}10$ & $k{=}10$ & $k{=}5$ & $k{=}10$ & $k{=}20$ & $k{=}10$ \\
\midrule
\multicolumn{12}{l}{\emph{Conventional pipeline} (each model's own design, losses and training; no poses as input)} \\
VGGT & own & -- & .019{\tiny$\pm$.029} & .050{\tiny$\pm$.034} & .094{\tiny$\pm$.064} & .029{\tiny$\pm$.022} & .403{\tiny$\pm$.246} & .500{\tiny$\pm$.006} & .504{\tiny$\pm$.008} & .499{\tiny$\pm$.025} & .504{\tiny$\pm$.008} \\
VGGT & true & .024{\tiny$\pm$.015} & .054{\tiny$\pm$.043} & .165{\tiny$\pm$.086} & .250{\tiny$\pm$.107} & .102{\tiny$\pm$.058} & .503{\tiny$\pm$.170} & .516{\tiny$\pm$.012} & .524{\tiny$\pm$.012} & .529{\tiny$\pm$.022} & .518{\tiny$\pm$.009} \\
CUT3R & own & .024{\tiny$\pm$.018} & .058{\tiny$\pm$.059} & .175{\tiny$\pm$.116} & .269{\tiny$\pm$.141} & .122{\tiny$\pm$.090} & .381{\tiny$\pm$.169} & .498{\tiny$\pm$.013} & .489{\tiny$\pm$.029} & .501{\tiny$\pm$.047} & .485{\tiny$\pm$.016} \\
CUT3R & true & .029{\tiny$\pm$.024} & .080{\tiny$\pm$.057} & .226{\tiny$\pm$.126} & .328{\tiny$\pm$.143} & .150{\tiny$\pm$.095} & .527{\tiny$\pm$.164} & .529{\tiny$\pm$.021} & .539{\tiny$\pm$.028} & .560{\tiny$\pm$.046} & .524{\tiny$\pm$.009} \\
Point3R & own & .013{\tiny$\pm$.017} & .042{\tiny$\pm$.030} & .166{\tiny$\pm$.112} & .228{\tiny$\pm$.133} & .109{\tiny$\pm$.079} & .413{\tiny$\pm$.199} & .491{\tiny$\pm$.020} & .492{\tiny$\pm$.030} & .486{\tiny$\pm$.030} & .481{\tiny$\pm$.020} \\
Point3R & true & .023{\tiny$\pm$.024} & .068{\tiny$\pm$.066} & .194{\tiny$\pm$.129} & .297{\tiny$\pm$.164} & .127{\tiny$\pm$.095} & .507{\tiny$\pm$.180} & .521{\tiny$\pm$.016} & .533{\tiny$\pm$.026} & .538{\tiny$\pm$.029} & .515{\tiny$\pm$.012} \\
\midrule
\multicolumn{12}{l}{\emph{Our pipeline} (same mixer idea; our data pipeline, losses and readout; true poses as input)} \\
VGGT mixer & true & .482{\tiny$\pm$.054} & .527{\tiny$\pm$.074} & .564{\tiny$\pm$.086} & .561{\tiny$\pm$.108} & .679{\tiny$\pm$.090} & \textbf{.495}{\tiny$\pm$.105} & .744{\tiny$\pm$.062} & \textbf{.753}{\tiny$\pm$.042} & .721{\tiny$\pm$.076} & .726{\tiny$\pm$.057} \\
CUT3R mixer & true & .471{\tiny$\pm$.056} & .529{\tiny$\pm$.075} & .558{\tiny$\pm$.082} & .557{\tiny$\pm$.106} & .675{\tiny$\pm$.093} & .490{\tiny$\pm$.108} & .739{\tiny$\pm$.056} & .746{\tiny$\pm$.042} & .727{\tiny$\pm$.069} & .731{\tiny$\pm$.054} \\
Point3R mixer & true & .472{\tiny$\pm$.056} & .523{\tiny$\pm$.068} & .565{\tiny$\pm$.084} & .557{\tiny$\pm$.103} & .688{\tiny$\pm$.076} & .494{\tiny$\pm$.112} & .742{\tiny$\pm$.060} & .748{\tiny$\pm$.047} & \textbf{.733}{\tiny$\pm$.072} & \textbf{.732}{\tiny$\pm$.049} \\
\textbf{Ours} & true & \textbf{.483}{\tiny$\pm$.057} & \textbf{.537}{\tiny$\pm$.072} & \textbf{.566}{\tiny$\pm$.079} & \textbf{.567}{\tiny$\pm$.103} & \textbf{.693}{\tiny$\pm$.083} & .492{\tiny$\pm$.102} & \textbf{.746}{\tiny$\pm$.060} & .748{\tiny$\pm$.052} & .730{\tiny$\pm$.080} & .729{\tiny$\pm$.054} \\
\midrule
Position-only control & true & .481{\tiny$\pm$.048} & .508{\tiny$\pm$.055} & .523{\tiny$\pm$.078} & .505{\tiny$\pm$.108} & .682{\tiny$\pm$.097} & .450{\tiny$\pm$.132} & .706{\tiny$\pm$.054} & .706{\tiny$\pm$.047} & .696{\tiny$\pm$.075} & .689{\tiny$\pm$.051} \\
\bottomrule
\end{tabular}}
\end{table*}

\subsection{Claim 1: our pipeline lifts every architecture}

\begin{figure*}[t]
\centering
\includegraphics[width=\textwidth]{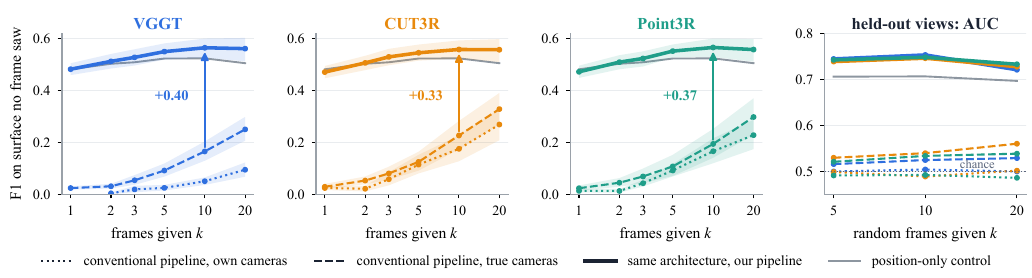}
\caption{\textbf{Claim 1.} Left three panels: unseen-surface F1 vs.\ $k$ (Protocol A, 20 test rooms, bands = 95\% bootstrap CI). Each architecture in its conventional pipeline (dotted: own cameras; dashed: true cameras) and in our pipeline (solid).
Arrows: the paired gain at $k{=}10$. Right: AUC on held-out views (Protocol B); chance is 0.5.}
\label{fig:claim1}
\end{figure*}

\cref{tab:main} and \cref{fig:claim1} put the two pipelines side by side.
In the conventional pipeline, all three architectures reconstruct what they see, with precision 0.50--0.53 on hidden voxels when given true cameras.
But at $k{=}10$ they fill only 10--15\% of the hidden surface, so F1 stays at 0.17--0.23, and their held-out-view AUC is close to chance.
With their own cameras the scores are lower still, because camera errors move the points.
This is the visible-only objective at work: points no frame sees get no gradient, so the models leave them empty.

In our pipeline, the same mixing ideas reach F1 0.56 and fill 0.68--0.69 at almost the same precision (0.49).
At $k{=}10$ the paired gain over the conventional models with true cameras is
+0.40 F1 for VGGT (CI [+0.36, +0.43]), +0.33 for CUT3R ([+0.28, +0.38]) and +0.37 for Point3R ([+0.33, +0.41]).
On held-out views the gain is +0.216, +0.194 and +0.210 AUC.
Every one of the 20 test rooms and, in Protocol B, the 15 new rooms improves, so \textbf{Claim 1 is robust for all three architectures and both protocols} (Holm-corrected $p\le9.2\cdot10^{-5}$).
The conventional models were read with the \emph{true} cameras here, so the gain does not come from better camera estimates.

Is this only a readout effect? No: every model in our pipeline also beats the position-only control.
Ours gains +0.038 AUC over it in Protocol B (19/20 rooms), and +0.043 on new rooms (14/15).
At $k{=}1$, however, F1 is close to the control, which simply predicts ``occupied near walls''. Image features add value from $k\ge2$.

\subsection{Claim 2: geometry-prior attention in the pipeline}

\begin{figure*}[t]
\centering
\includegraphics[width=\textwidth]{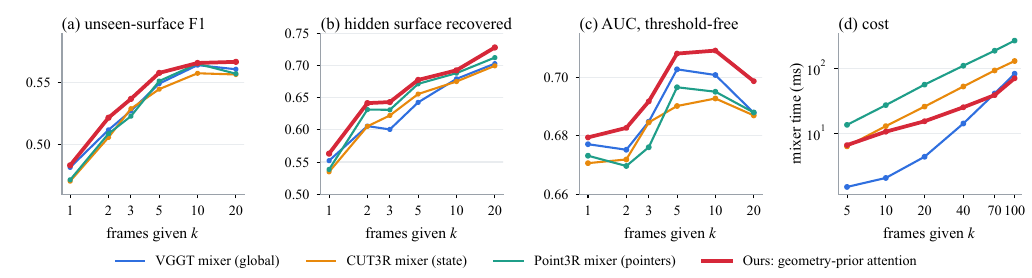}
\caption{\textbf{Claim 2: same pipeline, only the mixer differs.} (a) Unseen-surface F1 and (b) fill vs.\ $k$ (Protocol A means; per-room tests in \cref{tab:claim2}).
(c) Threshold-free AUC on the hidden voxels of Protocol A. (d) Mixer time per scene vs.\ $k$ (log--log; RTX 4060, bf16, median of 5).}
\label{fig:claim2}
\end{figure*}

\begin{table}[t]
\centering
\caption{\textbf{Claim 2: ours vs.\ each mixer inside the same pipeline} (only the cross-view mixer differs).
Per room, ours $-$ mixer averaged over $k$; mean, bootstrap 95\% CI over rooms, rooms won.
Bold: CI excludes 0. Bottom: mixer time per scene (mixer vs.\ ours; RTX 4060, bf16).}
\label{tab:claim2}
\setlength{\tabcolsep}{2.5pt}
\resizebox{\columnwidth}{!}{%
\begin{tabular}{l ccc}
\toprule
ours $-$ & VGGT mixer & CUT3R mixer & Point3R mixer \\
\midrule
F1 (A) & +.006 {\tiny[-.003, +.015]} 12/20 & \textbf{+.011} {\tiny[+.004, +.020]} 16/20 & +.009 {\tiny[-.001, +.020]} 14/20 \\
Fill (A) & \textbf{+.027} {\tiny[+.007, +.046]} 14/20 & \textbf{+.025} {\tiny[+.007, +.044]} 14/20 & +.012 {\tiny[-.007, +.033]} 10/20 \\
Prec. (A) & -.004 {\tiny[-.015, +.007]} 7/20 & +.003 {\tiny[-.008, +.014]} 11/20 & +.006 {\tiny[-.006, +.019]} 10/20 \\
AUC (A) & +.007 {\tiny[-.002, +.017]} 12/20 & \textbf{+.012} {\tiny[+.004, +.020]} 13/20 & \textbf{+.012} {\tiny[+.003, +.021]} 15/20 \\
AUC (B, test) & +.002 {\tiny[-.005, +.009]} 9/20 & +.004 {\tiny[-.002, +.010]} 11/20 & +.000 {\tiny[-.006, +.006]} 10/20 \\
AUC (B, new) & \textbf{+.007} {\tiny[+.003, +.012]} 13/15 & +.000 {\tiny[-.005, +.005]} 6/15 & +.003 {\tiny[-.006, +.012]} 9/15 \\
\midrule
Time, $k{=}10$ (ms) & \textbf{2.1} vs. 10.7 & 13.1 vs. \textbf{10.7} & 27.5 vs. \textbf{10.7} \\
Time, $k{=}40$ (ms) & \textbf{14.3} vs. 25.4 & 53.1 vs. \textbf{25.4} & 110.9 vs. \textbf{25.4} \\
Time, $k{=}100$ (ms) & 83.4 vs. \textbf{71.0} & 131.0 vs. \textbf{71.0} & 269.9 vs. \textbf{71.0} \\
\bottomrule
\end{tabular}}
\end{table}

The pipeline explains most of the gain. With it fixed, does it still matter how views are mixed? \cref{fig:claim2} and \cref{tab:claim2} compare the four mixers.
Ours has the highest mean F1 and fill at every $k$.
It recovers more hidden surface than the VGGT mixer (+0.027 fill, CI [+0.007, +0.046]) and the CUT3R mixer (+0.025, [+0.007, +0.044]), in 14/20 rooms each and at equal precision. Both effects are supported, though the sign test alone does not reach significance ($p=0.058$).
Its F1 gain over the CUT3R mixer is robust (+0.011, 16/20 rooms, Holm $p=0.018$); against the VGGT and Point3R mixers it is positive but not significant.
On the hidden voxels of Protocol A, its AUC is also higher than that of the CUT3R and Point3R mixers (+0.012 each, supported).
On held-out views the mixers tie, except for a small robust win over the VGGT mixer on new rooms (+0.007 AUC, 13/15).
So the geometry prior helps decide \emph{how much} hidden surface to fill near what is seen, but barely changes how hidden voxels are ranked. We state Claim 2 only for filled surface and cost.

\textbf{Cost.} Our mixer is linear in $k$: from $k{=}5$ to $100$ its time grows $\times$11, against $\times$56 for global attention.
At $k{=}100$ it is 1.2$\times$, 1.8$\times$ and 3.8$\times$ faster than the VGGT, CUT3R and Point3R mixers.
Below about 70 frames, the fused global attention kernel~\cite{dao2022flashattention} of the VGGT mixer is faster.

\subsection{Does it carry over to depth and objects?}
\label{sec:objects}

\textbf{Depth.}
The attention prior is only as good as the depth behind it.
On the 20 test rooms with 10 given frames, the depth our model reads from RGB has a patch-level abs-rel of 0.204, against 0.433 for a per-patch prior computed on the training rooms.
The coarse layout is right, and errors concentrate at depth edges and at far, thin structures (\cref{app:depth}).
This is why each patch carries its uncertainty $\sigma_i$ into the attention, and not only its position.

\textbf{Objects.}
The pose study asked what a model knows about objects that the cameras missed. We can now ask the same of the completion model.
We call an object \emph{found} if at least 70\% of its surface is predicted and at least 50\% of the predictions near it are real, so predicting surface everywhere does not help.
Among objects the frames did not fully see, our model finds 50\%, 61\% and 71\% at $k=5,10,20$.
A VGGT-style model from our old pipeline finds 42--58\%, the position-only control 36--41\%, and the released VGGT-1B, run zero-shot, 0--12\%.
The gain comes from \emph{partly} seen objects, where ours finds 64\% with 5 frames.
For objects not seen at all, the control finds more (35\% vs.\ 26\%), because its habit of placing walls everywhere sometimes covers furniture by chance.
This matches how we trained: the model completes what is near the evidence, and has not learned to invent what is far from it.
\cref{app:qual,app:objects} show a full room, a single shelf and all object counts.

\subsection{Ablation: how we got here}
\label{sec:ablation}

\begin{table*}[t]
\centering
\caption{\textbf{Ablation: the history of the method} (20 test rooms, Protocol A; mean{\tiny$\pm$std} over rooms).
Depth: supervised histogram KL vs.\ distillation of the frozen depth autoencoder (AE). Teacher: frames seen by the EMA teacher
(``100-view'' = all pool frames, BYOL at ray points; ``prefix'' = adaptive greedy prefix; ``threshold'' = the student's frames
plus the frames that see the asked near-hidden voxels, \cref{sec:pipeline}). ``mean $k$'' = per-room mean over $k\in\{1,2,3,5,10,20\}$.
AP: full-room probe average precision on all labelled voxels. $k_{95}$: the proposal's metric, first $k$ at which AP reaches 95\% of its value at
$k{=}100$ (geometry alone, i.e.\ counting what is observed, needs $k_{95}{=}70$). Depth abs-rel: 10 given frames, patch level, vs.\ LiDAR.}
\label{tab:ablation}
\setlength{\tabcolsep}{3pt}
\resizebox{\textwidth}{!}{%
\begin{tabular}{cl cc cccc cc cc c}
\toprule
& & & & \multicolumn{4}{c}{unseen surface, $k{=}10$} & \multicolumn{2}{c}{mean $k$} & \multicolumn{2}{c}{full room} & depth \\
\cmidrule(lr){5-8} \cmidrule(lr){9-10} \cmidrule(lr){11-12}
& Model & Depth & Teacher & F1 $\uparrow$ & Fill $\uparrow$ & Prec. $\uparrow$ & AUC $\uparrow$ & F1 $\uparrow$ & AUC $\uparrow$ & AP@10 $\uparrow$ & $k_{95}$ & abs-rel $\downarrow$ \\
\midrule
(a) & Frozen DINOv2-S, views independent & -- & -- & .544{\tiny$\pm$.086} & \textbf{.750}{\tiny$\pm$.079} & .440{\tiny$\pm$.114} & .685{\tiny$\pm$.110} & .523{\tiny$\pm$.063} & .679{\tiny$\pm$.083} & .580{\tiny$\pm$.091} & 14 & -- \\
(b) & Streaming slots, initial Gaussian geometry prior & AE & prefix & .529{\tiny$\pm$.095} & .638{\tiny$\pm$.137} & .478{\tiny$\pm$.117} & .666{\tiny$\pm$.132} & .507{\tiny$\pm$.071} & .665{\tiny$\pm$.097} & .542{\tiny$\pm$.072} & 5 & -- \\
(c) & VGGT-style alternating attention & KL & 100-view & .543{\tiny$\pm$.078} & .664{\tiny$\pm$.098} & .475{\tiny$\pm$.100} & .684{\tiny$\pm$.108} & .514{\tiny$\pm$.060} & .678{\tiny$\pm$.085} & .601{\tiny$\pm$.100} & 18 & -- \\
(d) & Two-stream + scene memory & KL & 100-view & .559{\tiny$\pm$.082} & .712{\tiny$\pm$.092} & .475{\tiny$\pm$.111} & .696{\tiny$\pm$.101} & .534{\tiny$\pm$.063} & .688{\tiny$\pm$.077} & .602{\tiny$\pm$.092} & 15 & .213{\tiny$\pm$.071} \\
(e) & (d) with depth-AE distillation & AE & 100-view & .558{\tiny$\pm$.087} & .698{\tiny$\pm$.090} & .483{\tiny$\pm$.118} & .695{\tiny$\pm$.095} & .526{\tiny$\pm$.064} & .684{\tiny$\pm$.070} & .599{\tiny$\pm$.093} & 20 & .212{\tiny$\pm$.067} \\
(f) & \textbf{Ours}: (e) + geometry-prior attention & AE & threshold & \textbf{.566}{\tiny$\pm$.079} & .693{\tiny$\pm$.083} & \textbf{.492}{\tiny$\pm$.102} & \textbf{.709}{\tiny$\pm$.090} & \textbf{.539}{\tiny$\pm$.065} & \textbf{.695}{\tiny$\pm$.076} & \textbf{.624}{\tiny$\pm$.093} & 20 & .204{\tiny$\pm$.064} \\
\bottomrule
\end{tabular}}
\end{table*}

\begin{figure}[t]
\centering
\includegraphics[width=\columnwidth]{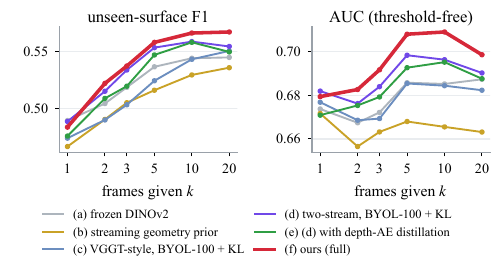}
\caption{\textbf{Ablation} (Protocol A, 20 test rooms): unseen-surface F1 and AUC vs.\ $k$ for the models of \cref{tab:ablation}.}
\label{fig:ablation}
\end{figure}

The final model was not our first idea. \cref{tab:ablation} and \cref{fig:ablation} follow the history of the method on the same rooms, and most steps answer a problem of the one before.
\textbf{(a)} Frozen DINOv2 features, read view by view, already beat the control (F1 0.544 vs.\ 0.523), but with low precision.
\textbf{(b)} Our first geometry prior assigned patches to memory slots~\cite{locatello2020slot}. This hard assignment lost detail and gave the worst row, which is why the prior moved into the attention logits.
\textbf{(c, d)} In our old pipeline the teacher saw all 100 frames and depth was supervised by a histogram KL~\cite{hinton2015distilling}. The VGGT-style model (c) does not beat frozen features; two streams with a scene memory (d) do.
\textbf{(e)} Replacing the KL by autoencoder distillation gives better depth on training rooms (abs-rel 0.153 vs.\ 0.195), but ties with (d) on test rooms.
\textbf{(f)} Geometry-prior attention, near-hidden questions and the threshold-based teacher together give the best F1, precision, AUC, AP and test depth.
Paired over rooms, (f) beats (a) by +0.016 F1 (CI [+0.003, +0.029]), (b) by +0.032, (c) by +0.025, and (e) by +0.013 F1 and +0.011 AUC (16/20 rooms). Against (d) the gain is positive but not significant (+0.005 F1, +0.007 AUC).

\textbf{How many views matter?} Counting what the frames observe needs $k_{95}=70$ frames to reach 95\% of its 100-frame value.
The learned representations of \cref{tab:ablation} get there with 5 to 20. The number of views that matter to a trained model is much smaller than geometry suggests.

\textbf{Caveat.} Rows (c)--(e) used an earlier trainer (3{,}000 steps, batch 12), so (e)$\to$(f) changes the pipeline, the mixer and the schedule together. \cref{tab:claim2} is the test that isolates the mixer. Single-factor ablations of the losses were not finished and are not reported.

\section{Discussion and limitations}
\label{sec:discussion}

\textbf{The questions matter most.}
The largest effect in this paper comes from \emph{which questions are asked}, not from the architecture.
Our two studies use different backbones, data and tasks, yet they agree: the gain of the pose encoder lasts longest for objects no camera saw, and every completion model learns hidden surface only once training asks for it.
This suggests that 3D foundation models could learn to complete by changing their data pipeline alone.

\textbf{Limitations.}
(i) \emph{Scale.} The completion models use 200 rooms, 4.4\% of the ARKitScenes training videos, on one 8\,GB GPU, with one training seed per model.
(ii) \emph{Baselines} follow the papers' designs and losses, but are small and trained on our rooms; their numbers are not those of the released checkpoints.
(iii) \emph{Poses} are given to our pipeline, which is why Claim 1 is stated against conventional models with true cameras.
(iv) \emph{Claim 2 is modest}: 1--3 points, and significant only against some mixers.
(v) \emph{Depth is motivated, not isolated.} The pose study shows what is missing without depth, and the learned $\beta$ shows that the prior is used, but we did not train the completion model without depth.
(vi) \emph{Sparse mixing.} At $k{=}10$, 52\% of patches have no other-view neighbour in their cell, and refined depth can be worse than the first estimate (abs-rel 0.22 vs.\ 0.12 on one room).

\textbf{Next steps.}
Near-hidden accuracy is 0.71 on training rooms and 0.63 on test rooms, a gap that more rooms should close, so we plan to use all of ARKitScenes and ScanNet~\cite{dai2017scannet}, with a larger encoder.
A nearest-neighbour fallback would give every patch some context at the same $O(kGm)$ cost.
Because our attention is local in 3D and linear in $k$, it also fits a state that is updated view by view.
Finally, a model that knows what is near-hidden could choose the next camera by the space it would reveal.

\section{Conclusion}
We asked whether a model can represent the part of a room that no frame saw.
Poses let views be combined, and predicting unseen views teaches an encoder about objects outside every frame, but poses alone leave the distance open.
Distilled depth closes that gap: patches become uncertain 3D points, and views meet where they may see the same place.
What remains is to ask the right questions. With training questions that can be inferred, and a teacher that sees the answers, VGGT-, CUT3R- and Point3R-style models turn from reconstructors of the visible into completers of the hidden.
Inside that pipeline, geometry-prior attention fills the most hidden surface on average, and scales linearly with the number of views.

\clearpage
{\small
\bibliographystyle{ieeenat_fullname}
\bibliography{main,unseen_views/uv_refs}

@inproceedings{wang2025vggt,
  title={{VGGT}: Visual Geometry Grounded Transformer},
  author={Wang, Jianyuan and Chen, Minghao and Karaev, Nikita and Vedaldi, Andrea and Rupprecht, Christian and Novotny, David},
  booktitle={CVPR},
  year={2025}
}

@inproceedings{wang2025cut3r,
  title={Continuous {3D} Perception Model with Persistent State},
  author={Wang, Qianqian and Zhang, Yifei and Holynski, Aleksander and Efros, Alexei A. and Kanazawa, Angjoo},
  booktitle={CVPR},
  year={2025}
}

@inproceedings{wu2025point3r,
  title={{Point3R}: Streaming {3D} Reconstruction with Explicit Spatial Pointer Memory},
  author={Wu, Yuqi and Zheng, Wenzhao and Zhou, Jie and Lu, Jiwen},
  booktitle={NeurIPS},
  year={2025}
}

@inproceedings{wang2024dust3r,
  title={{DUSt3R}: Geometric {3D} Vision Made Easy},
  author={Wang, Shuzhe and Leroy, Vincent and Cabon, Yohann and Chidlovskii, Boris and Revaud, Jerome},
  booktitle={CVPR},
  year={2024}
}

@inproceedings{leroy2024mast3r,
  title={Grounding Image Matching in {3D} with {MASt3R}},
  author={Leroy, Vincent and Cabon, Yohann and Revaud, J{\'e}r{\^o}me},
  booktitle={ECCV},
  year={2024}
}

@inproceedings{wang2025spann3r,
  title={{3D} Reconstruction with Spatial Memory},
  author={Wang, Hengyi and Agapito, Lourdes},
  booktitle={3DV},
  year={2025}
}

@inproceedings{yang2025fast3r,
  title={{Fast3R}: Towards {3D} Reconstruction of 1000+ Images in One Forward Pass},
  author={Yang, Jianing and Sax, Alexander and Liang, Kevin J. and Henaff, Mikael and Tang, Hao and Cao, Ang and Chai, Joyce and Meier, Franziska and Feiszli, Matt},
  booktitle={CVPR},
  year={2025}
}

@inproceedings{schonberger2016colmap,
  title={Structure-from-Motion Revisited},
  author={Sch{\"o}nberger, Johannes L. and Frahm, Jan-Michael},
  booktitle={CVPR},
  year={2016}
}

@inproceedings{yao2018mvsnet,
  title={{MVSNet}: Depth Inference for Unstructured Multi-view Stereo},
  author={Yao, Yao and Luo, Zixin and Li, Shiwei and Fang, Tian and Quan, Long},
  booktitle={ECCV},
  year={2018}
}

@inproceedings{murez2020atlas,
  title={Atlas: End-to-End {3D} Scene Reconstruction from Posed Images},
  author={Murez, Zak and van As, Tarrence and Bartolozzi, James and Sinha, Ayan and Badrinarayanan, Vijay and Rabinovich, Andrew},
  booktitle={ECCV},
  year={2020}
}

@inproceedings{sun2021neuralrecon,
  title={{NeuralRecon}: Real-Time Coherent {3D} Reconstruction from Monocular Video},
  author={Sun, Jiaming and Xie, Yiming and Chen, Linghao and Zhou, Xiaowei and Bao, Hujun},
  booktitle={CVPR},
  year={2021}
}

@inproceedings{sayed2022simplerecon,
  title={{SimpleRecon}: {3D} Reconstruction Without {3D} Convolutions},
  author={Sayed, Mohamed and Gibson, John and Watson, Jamie and Prisacariu, Victor and Firman, Michael and Godard, Cl{\'e}ment},
  booktitle={ECCV},
  year={2022}
}

@inproceedings{newcombe2011kinectfusion,
  title={{KinectFusion}: Real-Time Dense Surface Mapping and Tracking},
  author={Newcombe, Richard A. and Izadi, Shahram and Hilliges, Otmar and Molyneaux, David and Kim, David and Davison, Andrew J. and Kohli, Pushmeet and Shotton, Jamie and Hodges, Steve and Fitzgibbon, Andrew},
  booktitle={ISMAR},
  year={2011}
}

@inproceedings{curless1996volumetric,
  title={A Volumetric Method for Building Complex Models from Range Images},
  author={Curless, Brian and Levoy, Marc},
  booktitle={SIGGRAPH},
  year={1996}
}

@article{kutulakos2000carving,
  title={A Theory of Shape by Space Carving},
  author={Kutulakos, Kiriakos N. and Seitz, Steven M.},
  journal={IJCV},
  volume={38},
  number={3},
  pages={199--218},
  year={2000}
}

@inproceedings{song2017sscnet,
  title={Semantic Scene Completion from a Single Depth Image},
  author={Song, Shuran and Yu, Fisher and Zeng, Andy and Chang, Angel X. and Savva, Manolis and Funkhouser, Thomas},
  booktitle={CVPR},
  year={2017}
}

@inproceedings{cao2022monoscene,
  title={{MonoScene}: Monocular {3D} Semantic Scene Completion},
  author={Cao, Anh-Quan and de Charette, Raoul},
  booktitle={CVPR},
  year={2022}
}

@inproceedings{mescheder2019occupancy,
  title={Occupancy Networks: Learning {3D} Reconstruction in Function Space},
  author={Mescheder, Lars and Oechsle, Michael and Niemeyer, Michael and Nowozin, Sebastian and Geiger, Andreas},
  booktitle={CVPR},
  year={2019}
}

@inproceedings{mildenhall2020nerf,
  title={{NeRF}: Representing Scenes as Neural Radiance Fields for View Synthesis},
  author={Mildenhall, Ben and Srinivasan, Pratul P. and Tancik, Matthew and Barron, Jonathan T. and Ramamoorthi, Ravi and Ng, Ren},
  booktitle={ECCV},
  year={2020}
}

@inproceedings{yu2021pixelnerf,
  title={{pixelNeRF}: Neural Radiance Fields from One or Few Images},
  author={Yu, Alex and Ye, Vickie and Tancik, Matthew and Kanazawa, Angjoo},
  booktitle={CVPR},
  year={2021}
}

@inproceedings{wimbauer2023behind,
  title={Behind the Scenes: Density Fields for Single View Reconstruction},
  author={Wimbauer, Felix and Yang, Nan and Rupprecht, Christian and Cremers, Daniel},
  booktitle={CVPR},
  year={2023}
}

@article{eslami2018gqn,
  title={Neural Scene Representation and Rendering},
  author={Eslami, S. M. Ali and Rezende, Danilo Jimenez and Besse, Frederic and Viola, Fabio and Morcos, Ari S. and Garnelo, Marta and others},
  journal={Science},
  volume={360},
  number={6394},
  pages={1204--1210},
  year={2018}
}

@inproceedings{eigen2014depth,
  title={Depth Map Prediction from a Single Image using a Multi-Scale Deep Network},
  author={Eigen, David and Puhrsch, Christian and Fergus, Rob},
  booktitle={NeurIPS},
  year={2014}
}

@article{ranftl2022midas,
  title={Towards Robust Monocular Depth Estimation: Mixing Datasets for Zero-Shot Cross-Dataset Transfer},
  author={Ranftl, Ren{\'e} and Lasinger, Katrin and Hafner, David and Schindler, Konrad and Koltun, Vladlen},
  journal={TPAMI},
  volume={44},
  number={3},
  year={2022}
}

@inproceedings{ranftl2021dpt,
  title={Vision Transformers for Dense Prediction},
  author={Ranftl, Ren{\'e} and Bochkovskiy, Alexey and Koltun, Vladlen},
  booktitle={ICCV},
  year={2021}
}

@inproceedings{yang2024depthanything,
  title={Depth Anything: Unleashing the Power of Large-Scale Unlabeled Data},
  author={Yang, Lihe and Kang, Bingyi and Huang, Zilong and Xu, Xiaogang and Feng, Jiashi and Zhao, Hengshuang},
  booktitle={CVPR},
  year={2024}
}

@inproceedings{kendall2017uncertainty,
  title={What Uncertainties Do We Need in {Bayesian} Deep Learning for Computer Vision?},
  author={Kendall, Alex and Gal, Yarin},
  booktitle={NeurIPS},
  year={2017}
}

@inproceedings{hinton2015distilling,
  title={Distilling the Knowledge in a Neural Network},
  author={Hinton, Geoffrey and Vinyals, Oriol and Dean, Jeff},
  booktitle={NeurIPS Deep Learning Workshop},
  year={2015}
}

@inproceedings{romero2015fitnets,
  title={{FitNets}: Hints for Thin Deep Nets},
  author={Romero, Adriana and Ballas, Nicolas and Kahou, Samira Ebrahimi and Chassang, Antoine and Gatta, Carlo and Bengio, Yoshua},
  booktitle={ICLR},
  year={2015}
}

@article{vapnik2009lupi,
  title={A New Learning Paradigm: Learning Using Privileged Information},
  author={Vapnik, Vladimir and Vashist, Akshay},
  journal={Neural Networks},
  volume={22},
  number={5--6},
  pages={544--557},
  year={2009}
}

@inproceedings{lopezpaz2016unifying,
  title={Unifying Distillation and Privileged Information},
  author={Lopez-Paz, David and Bottou, L{\'e}on and Sch{\"o}lkopf, Bernhard and Vapnik, Vladimir},
  booktitle={ICLR},
  year={2016}
}

@inproceedings{gupta2016crossmodal,
  title={Cross Modal Distillation for Supervision Transfer},
  author={Gupta, Saurabh and Hoffman, Judy and Malik, Jitendra},
  booktitle={CVPR},
  year={2016}
}

@inproceedings{chong2022monodistill,
  title={{MonoDistill}: Learning Spatial Features for Monocular {3D} Object Detection},
  author={Chong, Zhiyu and Ma, Xinzhu and Zhang, Hong and Yue, Yuxin and Li, Haojie and Wang, Zhihui and Ouyang, Wanli},
  booktitle={ICLR},
  year={2022}
}

@inproceedings{chen2023bevdistill,
  title={{BEVDistill}: Cross-Modal {BEV} Distillation for Multi-View {3D} Object Detection},
  author={Chen, Zehui and Li, Zhenyu and Zhang, Shiquan and Fang, Liangji and Jiang, Qinhong and Zhao, Feng},
  booktitle={ICLR},
  year={2023}
}

@inproceedings{grill2020byol,
  title={Bootstrap Your Own Latent: A New Approach to Self-Supervised Learning},
  author={Grill, Jean-Bastien and Strub, Florian and Altch{\'e}, Florent and Tallec, Corentin and Richemond, Pierre H. and Buchatskaya, Elena and Doersch, Carl and Pires, Bernardo Avila and Guo, Zhaohan Daniel and Azar, Mohammad Gheshlaghi and Piot, Bilal and Kavukcuoglu, Koray and Munos, R{\'e}mi and Valko, Michal},
  booktitle={NeurIPS},
  year={2020}
}

@inproceedings{bardes2022vicreg,
  title={{VICReg}: Variance-Invariance-Covariance Regularization for Self-Supervised Learning},
  author={Bardes, Adrien and Ponce, Jean and LeCun, Yann},
  booktitle={ICLR},
  year={2022}
}

@inproceedings{tarvainen2017meanteacher,
  title={Mean Teachers are Better Role Models: Weight-Averaged Consistency Targets Improve Semi-Supervised Deep Learning Results},
  author={Tarvainen, Antti and Valpola, Harri},
  booktitle={NeurIPS},
  year={2017}
}

@inproceedings{he2020moco,
  title={Momentum Contrast for Unsupervised Visual Representation Learning},
  author={He, Kaiming and Fan, Haoqi and Wu, Yuxin and Xie, Saining and Girshick, Ross},
  booktitle={CVPR},
  year={2020}
}

@inproceedings{caron2021dino,
  title={Emerging Properties in Self-Supervised Vision Transformers},
  author={Caron, Mathilde and Touvron, Hugo and Misra, Ishan and J{\'e}gou, Herv{\'e} and Mairal, Julien and Bojanowski, Piotr and Joulin, Armand},
  booktitle={ICCV},
  year={2021}
}

@article{oquab2024dinov2,
  title={{DINOv2}: Learning Robust Visual Features without Supervision},
  author={Oquab, Maxime and Darcet, Timoth{\'e}e and Moutakanni, Th{\'e}o and Vo, Huy and Szafraniec, Marc and Khalidov, Vasil and others},
  journal={TMLR},
  year={2024}
}

@inproceedings{vaswani2017attention,
  title={Attention Is All You Need},
  author={Vaswani, Ashish and Shazeer, Noam and Parmar, Niki and Uszkoreit, Jakob and Jones, Llion and Gomez, Aidan N. and Kaiser, {\L}ukasz and Polosukhin, Illia},
  booktitle={NeurIPS},
  year={2017}
}

@inproceedings{dosovitskiy2021vit,
  title={An Image is Worth 16x16 Words: Transformers for Image Recognition at Scale},
  author={Dosovitskiy, Alexey and Beyer, Lucas and Kolesnikov, Alexander and Weissenborn, Dirk and Zhai, Xiaohua and Unterthiner, Thomas and Dehghani, Mostafa and Minderer, Matthias and Heigold, Georg and Gelly, Sylvain and Uszkoreit, Jakob and Houlsby, Neil},
  booktitle={ICLR},
  year={2021}
}

@inproceedings{jaegle2021perceiver,
  title={Perceiver: General Perception with Iterative Attention},
  author={Jaegle, Andrew and Gimeno, Felix and Brock, Andy and Vinyals, Oriol and Zisserman, Andrew and Carreira, Joao},
  booktitle={ICML},
  year={2021}
}

@inproceedings{locatello2020slot,
  title={Object-Centric Learning with Slot Attention},
  author={Locatello, Francesco and Weissenborn, Dirk and Unterthiner, Thomas and Mahendran, Aravindh and Heigold, Georg and Uszkoreit, Jakob and Dosovitskiy, Alexey and Kipf, Thomas},
  booktitle={NeurIPS},
  year={2020}
}

@article{child2019sparse,
  title={Generating Long Sequences with Sparse Transformers},
  author={Child, Rewon and Gray, Scott and Radford, Alec and Sutskever, Ilya},
  journal={arXiv preprint arXiv:1904.10509},
  year={2019}
}

@inproceedings{kitaev2020reformer,
  title={Reformer: The Efficient Transformer},
  author={Kitaev, Nikita and Kaiser, {\L}ukasz and Levskaya, Anselm},
  booktitle={ICLR},
  year={2020}
}

@inproceedings{dao2022flashattention,
  title={{FlashAttention}: Fast and Memory-Efficient Exact Attention with {IO}-Awareness},
  author={Dao, Tri and Fu, Daniel Y. and Ermon, Stefano and Rudra, Atri and R{\'e}, Christopher},
  booktitle={NeurIPS},
  year={2022}
}

@inproceedings{tancik2020fourier,
  title={Fourier Features Let Networks Learn High Frequency Functions in Low Dimensional Domains},
  author={Tancik, Matthew and Srinivasan, Pratul P. and Mildenhall, Ben and Fridovich-Keil, Sara and Raghavan, Nithin and Singhal, Utkarsh and Ramamoorthi, Ravi and Barron, Jonathan T. and Ng, Ren},
  booktitle={NeurIPS},
  year={2020}
}

@article{ba2016layernorm,
  title={Layer Normalization},
  author={Ba, Jimmy Lei and Kiros, Jamie Ryan and Hinton, Geoffrey E.},
  journal={arXiv preprint arXiv:1607.06450},
  year={2016}
}

@article{hendrycks2016gelu,
  title={Gaussian Error Linear Units ({GELUs})},
  author={Hendrycks, Dan and Gimpel, Kevin},
  journal={arXiv preprint arXiv:1606.08415},
  year={2016}
}

@inproceedings{loshchilov2019adamw,
  title={Decoupled Weight Decay Regularization},
  author={Loshchilov, Ilya and Hutter, Frank},
  booktitle={ICLR},
  year={2019}
}

@inproceedings{baruch2021arkitscenes,
  title={{ARKitScenes}: A Diverse Real-World Dataset for {3D} Indoor Scene Understanding Using Mobile {RGB-D} Data},
  author={Baruch, Gilad and Chen, Zhuoyuan and Dehghan, Afshin and Dimry, Tal and Feigin, Yuri and Fu, Peter and Gebauer, Thomas and Joffe, Brandon and Kurz, Daniel and Schwartz, Arik and Shulman, Elad},
  booktitle={NeurIPS Datasets and Benchmarks},
  year={2021}
}

@inproceedings{dai2017scannet,
  title={{ScanNet}: Richly-Annotated {3D} Reconstructions of Indoor Scenes},
  author={Dai, Angela and Chang, Angel X. and Savva, Manolis and Halber, Maciej and Funkhouser, Thomas and Nie{\ss}ner, Matthias},
  booktitle={CVPR},
  year={2017}
}

@article{alain2016probes,
  title={Understanding Intermediate Layers Using Linear Classifier Probes},
  author={Alain, Guillaume and Bengio, Yoshua},
  journal={arXiv preprint arXiv:1610.01644},
  year={2016}
}

@inproceedings{hewitt2019control,
  title={Designing and Interpreting Probes with Control Tasks},
  author={Hewitt, John and Liang, Percy},
  booktitle={EMNLP},
  year={2019}
}

@inproceedings{elbanani2024probe3d,
  title={Probing the {3D} Awareness of Visual Foundation Models},
  author={El Banani, Mohamed and Raj, Amit and Maninis, Kevis-Kokitsi and Kar, Abhishek and Li, Yuanzhen and Rubinstein, Michael and Sun, Deqing and Guibas, Leonidas and Johnson, Justin and Jampani, Varun},
  booktitle={CVPR},
  year={2024}
}

@article{efron1979bootstrap,
  title={Bootstrap Methods: Another Look at the Jackknife},
  author={Efron, Bradley},
  journal={The Annals of Statistics},
  volume={7},
  number={1},
  pages={1--26},
  year={1979}
}

@article{dixon1946sign,
  title={The Statistical Sign Test},
  author={Dixon, Wilfrid J. and Mood, Alexander M.},
  journal={Journal of the American Statistical Association},
  volume={41},
  number={236},
  pages={557--566},
  year={1946}
}

@article{fawcett2006roc,
  title={An Introduction to {ROC} Analysis},
  author={Fawcett, Tom},
  journal={Pattern Recognition Letters},
  volume={27},
  number={8},
  pages={861--874},
  year={2006}
}

@article{nemhauser1978submodular,
  title={An Analysis of Approximations for Maximizing Submodular Set Functions---{I}},
  author={Nemhauser, George L. and Wolsey, Laurence A. and Fisher, Marshall L.},
  journal={Mathematical Programming},
  volume={14},
  number={1},
  pages={265--294},
  year={1978}
}

@article{feige1998setcover,
  title={A Threshold of $\ln n$ for Approximating Set Cover},
  author={Feige, Uriel},
  journal={Journal of the ACM},
  volume={45},
  number={4},
  pages={634--652},
  year={1998}
}

@misc{petersen2012matrix,
  title={The Matrix Cookbook},
  author={Petersen, Kaare Brandt and Pedersen, Michael Syskind},
  year={2012},
  note={Technical University of Denmark}
}

@inproceedings{smith2019superconvergence,
  title={Super-convergence: Very fast training of neural networks using large learning rates},
  author={Smith, Leslie N. and Topin, Nicholay},
  booktitle={Artificial Intelligence and Machine Learning for Multi-Domain Operations Applications},
  series={Proc. SPIE},
  volume={11006},
  year={2019}
}

@article{holm1979simple,
  title={A simple sequentially rejective multiple test procedure},
  author={Holm, Sture},
  journal={Scandinavian Journal of Statistics},
  volume={6},
  number={2},
  pages={65--70},
  year={1979}
}

@inproceedings{sajjadi2022srt,
  title={Scene Representation Transformer: Geometry-Free Novel View Synthesis Through Set-Latent Scene Representations},
  author={Sajjadi, Mehdi S. M. and Meyer, Henning and Pot, Etienne and Bergmann, Urs and Greff, Klaus and Radwan, Noha and Vora, Suhani and Lu{\v{c}}i{\'c}, Mario and Duckworth, Daniel and Dosovitskiy, Alexey and Uszkoreit, Jakob and Funkhouser, Thomas and Tagliasacchi, Andrea},
  booktitle={CVPR},
  year={2022}
}

@inproceedings{wei2022maskfeat,
  title={Masked Feature Prediction for Self-Supervised Visual Pre-Training},
  author={Wei, Chen and Fan, Haoqi and Xie, Saining and Wu, Chao-Yuan and Yuille, Alan and Feichtenhofer, Christoph},
  booktitle={CVPR},
  year={2022}
}

@inproceedings{zhou2019continuity,
  title={On the Continuity of Rotation Representations in Neural Networks},
  author={Zhou, Yi and Barnes, Connelly and Lu, Jingwan and Yang, Jimei and Li, Hao},
  booktitle={CVPR},
  year={2019}
}
}

\clearpage
\onecolumn
\raggedbottom   
\appendix
\renewcommand{\thesection}{\Alph{section}}
\setcounter{section}{0}
\begin{center}
{\Large\bfseries Appendix}
\end{center}
\addcontentsline{toc}{section}{Appendix}

\noindent
The appendix follows the order of the paper.
\cref{app:sota} describes the three architectures we compare with. \cref{app:uv} completes the pose study, and \cref{app:train} the training of the completion model.
\cref{app:data,app:depth,app:byol} show the data, the depth and the teacher on real rooms.
\cref{app:qual,app:objects,app:tables} give further results.

\section{The three architectures we compare with}
\label{app:sota}

\begin{figure}[H]
\centering
\includegraphics[width=0.66\textwidth]{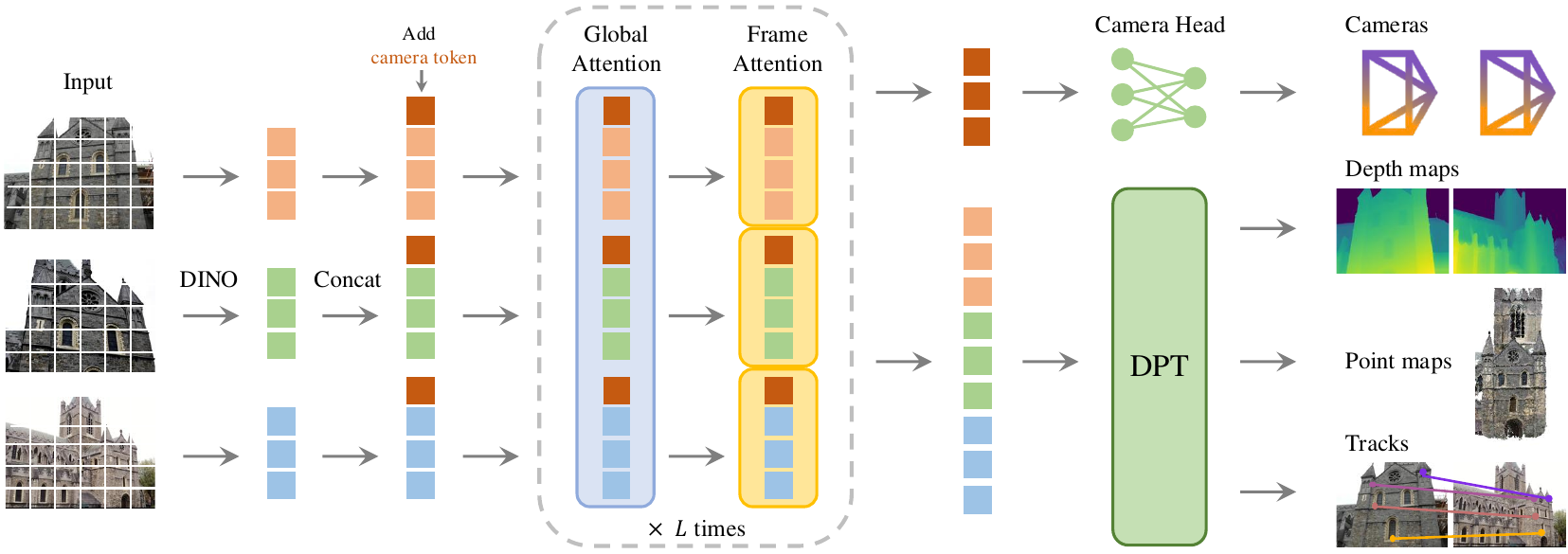}\\[2pt]
{\footnotesize (a) VGGT~\cite{wang2025vggt}: all frames attend to each other.}\\[6pt]
\includegraphics[width=0.66\textwidth]{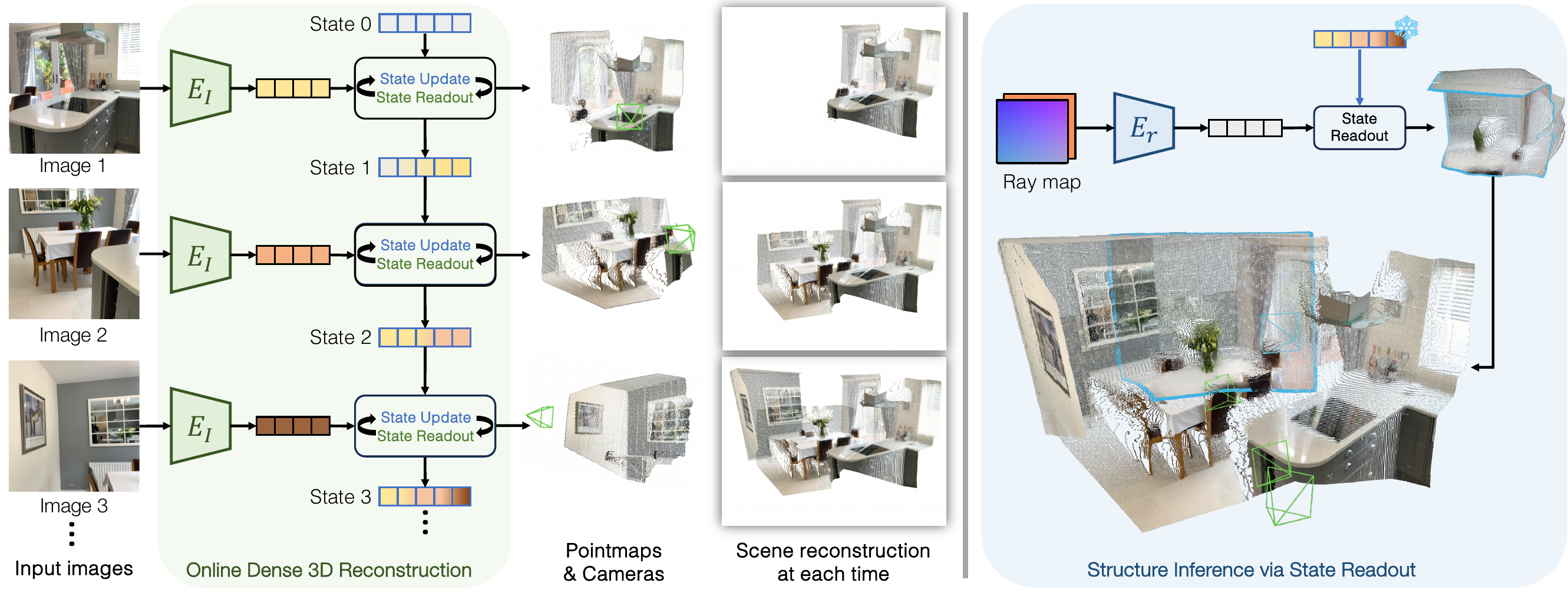}\\[2pt]
{\footnotesize (b) CUT3R~\cite{wang2025cut3r}: frames read from and write to a persistent state.}\\[6pt]
\includegraphics[width=0.66\textwidth]{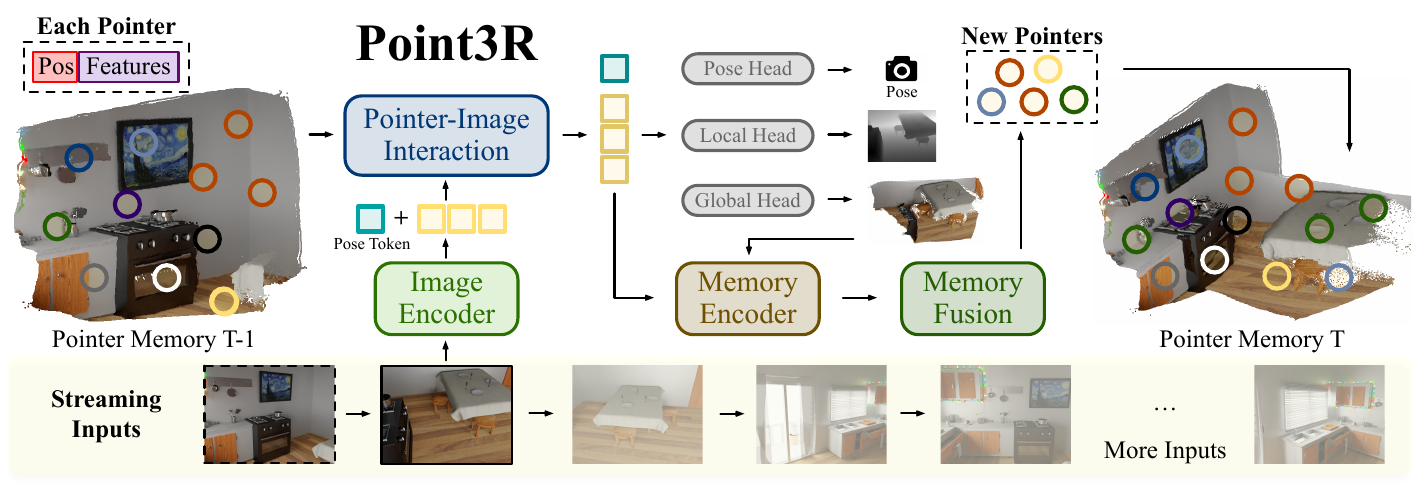}\\[2pt]
{\footnotesize (c) Point3R~\cite{wu2025point3r}: frames interact with a memory of 3D pointers.}
\caption{\textbf{The three 3D foundation models we compare with}, reproduced from the original papers (arXiv sources) for reference.}
\label{fig:sota}
\end{figure}

\cref{fig:sota} shows the three models as drawn in their papers. They differ in how one view learns about another, which is exactly the part that Claim 2 exchanges, so we describe that part for each.

\textbf{VGGT}~\cite{wang2025vggt} is a feed-forward transformer. Each frame's DINO tokens get a camera token and register tokens, and $L$ blocks alternate attention within a frame and over all frames.
A camera head predicts intrinsics and extrinsics (frame 1 is the world frame), and DPT heads~\cite{ranftl2021dpt} predict depth, point maps and their confidences.
The loss is a camera Huber loss plus confidence-weighted depth and point-map errors with gradient terms.

\textbf{CUT3R}~\cite{wang2025cut3r} is a recurrent model whose state tokens persist over the stream.
For each frame, the image tokens and a pose token interact with the state through two intertwined decoders, and the updated state replaces the old one.
Heads predict self-frame and world point maps with confidences, and the camera pose.
During training, a frame is sometimes replaced by its raymap, which reads the state without updating it. This makes CUT3R the closest prior model to our task.

\textbf{Point3R}~\cite{wu2025point3r} keeps an explicit memory of pointers, each with a 3D position and a feature.
Image tokens and pointers interact through a 3D hierarchical rotary position encoding.
New pointers come from the current frame's point map; a new pointer is merged with the nearest old one if it is within a distance threshold, and appended otherwise.

\textbf{Our re-implementations.} All three use frozen DINOv2-S tokens ($14\times18$ patches) instead of a ViT-L, width 256, outputs at $56\times72$, and the same 200 rooms and 4{,}500 steps.
CUT3R and Point3R get two trainable frame blocks, since their encoders are trained.
VGGT's tracking head is dropped, because we have no track labels. Point3R uses its curriculum (5 frames without fusion, then 8 with fusion).
When read out with their own cameras, the predictions are aligned by one similarity transform; with true cameras, VGGT also gets the true scale.
In the \emph{controlled} mixers, Point3R's 3D RoPE is replaced by the Fourier point code used everywhere else, and its learned merge by a mean merge per 20\,cm voxel after a learned pointer update.

\section{The pose study in detail}
\label{app:uv}
\label{app:pose}

\begin{figure}[H]
\centering
\includegraphics[width=0.95\textwidth]{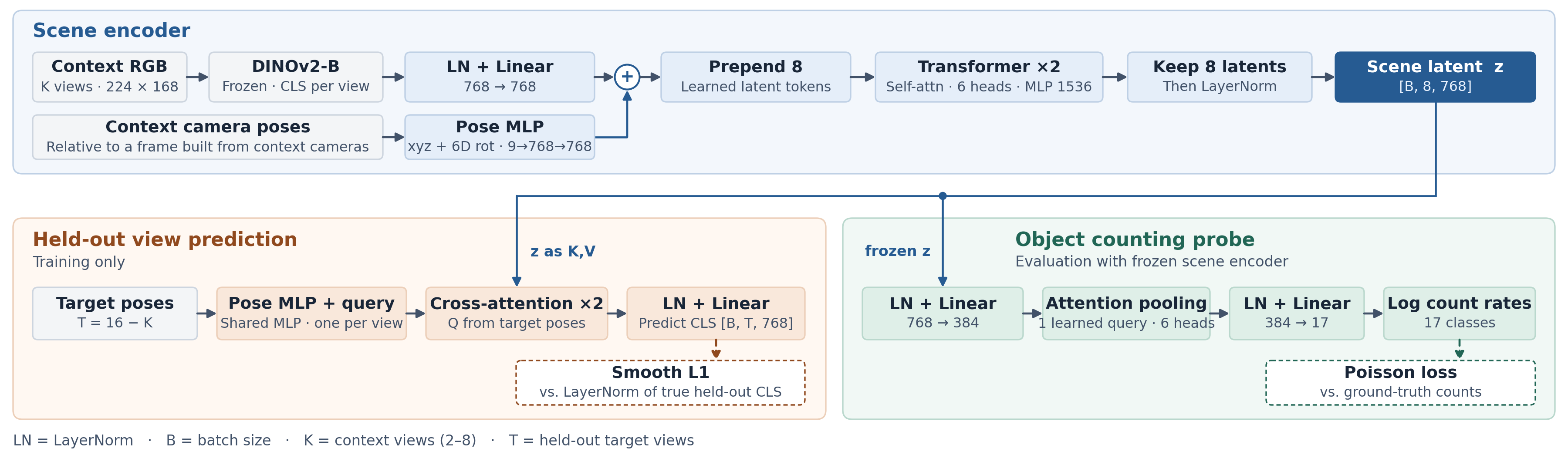}
\caption{\textbf{Pose cross-attention model.} Top: the scene encoder turns $K$ posed views into eight latents $z$. Bottom left: during training, target poses query $z$ by cross-attention to predict held-out views. Bottom right: the counting probe reads the frozen $z$.}
\label{fig:posearch}
\end{figure}

\cref{fig:posearch} shows every layer of the encoder of \cref{sec:unseen}, the head it is trained with, and the probe that tests it.

\textbf{Encoder and predictor.} Poses are expressed in a gravity-aligned frame built from the given cameras only, and the same pose MLP serves given and held-out views.
The target is the layer-normalised DINOv2 token of the held-out view, under a smooth-$\ell_1$ loss. It is fixed, so it cannot collapse.
All blocks have width 768, six heads, an MLP ratio of 2 and no dropout. The model has 20.7M trainable parameters, 10.7M of them in the encoder.
We use 4{,}486 training scans, 10\% of them held out for model selection. Each step draws 16 of a scan's 32 views, gives the encoder $k\sim\mathcal U\{2,\dots,8\}$ of them, and predicts the rest.
We train for 20{,}000 steps with AdamW (batch of 64 scans, weight decay 0.05, gradient clipping at 1.0). The learning rate rises to $3\times10^{-4}$ over 1{,}000 steps and then follows a cosine decay. We keep the checkpoint with the lowest loss at $k{=}4$ on the held-out training scans.
There, the loss is 0.265, against 0.376 for the mean of the given features and 0.495 for the feature of the nearest camera.

\textbf{Probes.} Each task has its own probe, fitted separately for every representation, $k$ and seed, with the encoder frozen. Within a task, the probe is the same for every representation.
For counting, one learned query attends to the tokens and a linear layer outputs the 17 expected counts, under a Poisson loss.
For location and visibility, two cross-attention blocks read the tokens. The query is a learned class embedding for location, under a smooth-$\ell_1$ loss on the 3D centre, and the code of the new camera's pose for visibility, under a binary cross-entropy loss.
All probes have width 384 and train for 60 epochs with AdamW (batch of 128 scans, learning rate $10^{-3}$, cosine decay). We keep the epoch with the best validation score.
For raw + pose, the pose MLP is trained together with the probe. The encoder trained on counts has the same architecture, starts from random weights, and is trained together with the counting probe at each $k$.
Location is tested on 1{,}831 objects, with five fixed view subsets per scan.

\textbf{What we compare.} Raw DINOv2 tokens show what the frozen features already know. Raw tokens plus a \emph{learned} pose code have the same inputs as our encoder, so they show what comes from merely knowing where the cameras are.
Our encoder with random weights shows what comes from the architecture alone. The encoder trained directly on counts is a reference for what the same network can reach with labels.
Counting is scored by the mean absolute error on the classes present, where always predicting the training mean gives 1.18. Location is scored by the distance to the true 3D centre, and new-view visibility by ROC-AUC over four held-out cameras.

\begin{figure}[H]
\centering
\includegraphics[width=0.88\textwidth]{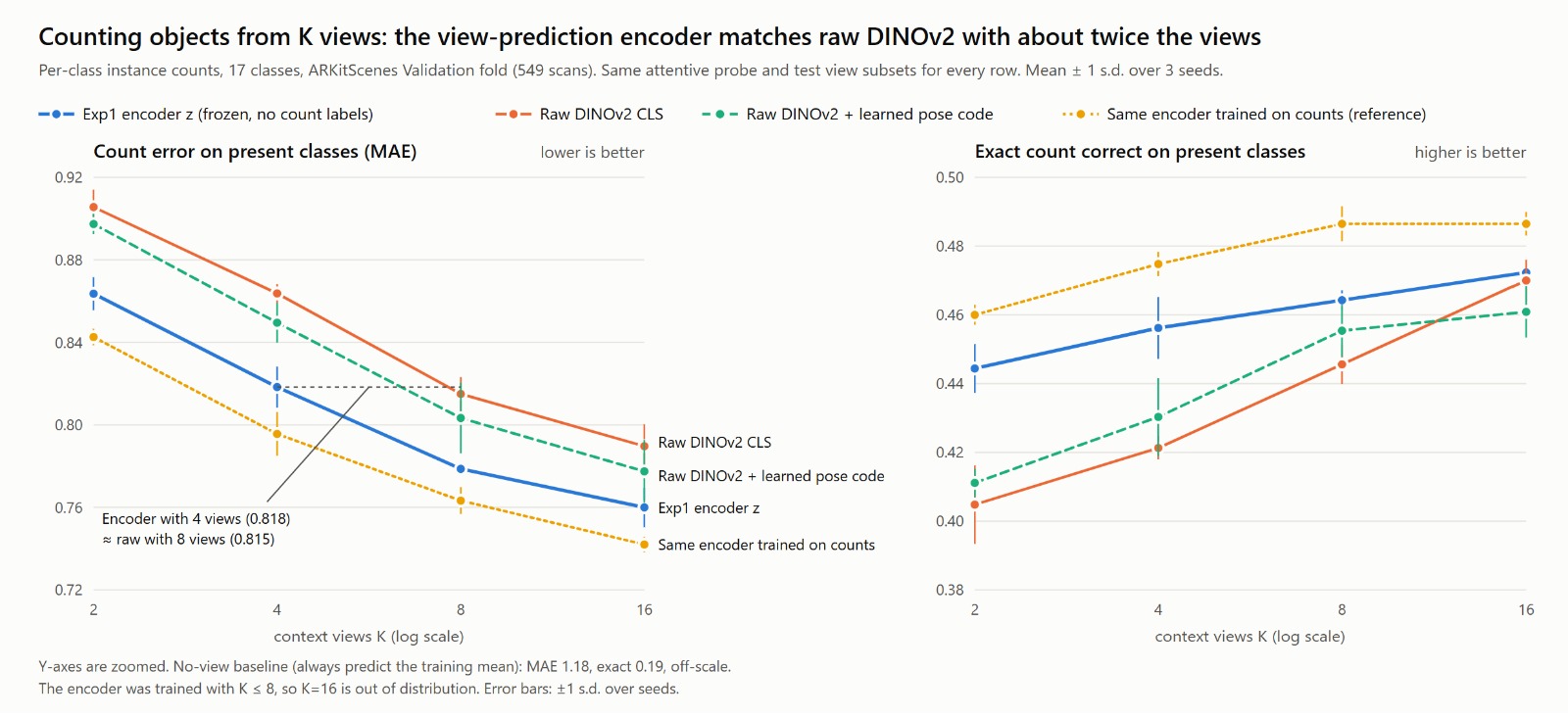}
\caption{\textbf{Counting objects from $K$ views} (549 validation scans, 17 classes, mean $\pm1$ s.d.\ over three seeds). Left: count error on the classes present, lower is better. Right: share of exact counts, higher is better. ``Exp1 encoder'' is our view-prediction encoder.}
\label{fig:posecounts}
\end{figure}

\cref{fig:posecounts} looks more closely at counting, the task with the largest gain in views.

\textbf{Reading the plot.} On the left, our encoder with 4 views (0.818) matches raw DINOv2 with 8 views (0.815). Against the stronger baseline that also knows the poses, 4 views are worth 6.4 (\cref{tab:uvviews}).
Its curve lies between raw + pose and the same encoder trained directly on counts, and at $k{=}4$ it closes 58\% of that gap without ever seeing a count.
On the right, the lead in exact counts is clear for few views and has closed against raw DINOv2 at $k{=}16$, which is outside the training range.

\textbf{Limits.} For object \emph{presence} the code is no better than raw tokens overall (mAP 0.784 vs.\ 0.781 at $k{=}4$), probably because the room type already predicts most classes.
Visibility labels test the camera frustum and ignore occlusion.
The backbone, training scans and tasks differ from \cref{sec:exp}, so the numbers of the two studies should not be compared directly.
We did not test patch rays or depth inside this encoder.

\section{Training the completion model}
\label{app:train}

The pose study motivates the design; this section gives what is needed to train the completion model again.
\cref{alg:train} puts the pipeline of \cref{sec:pipeline} in order. The student frames $S$ are the first $k$ frames of the pool half of the time, and a random subset otherwise.

\begin{algorithm}[H]
\caption{One training step (per room; batch of 8 rooms).}
\label{alg:train}
\small
\begin{algorithmic}[1]
\Require 100-frame pool $\mathcal P$, student $\theta$, EMA teacher $\bar\theta$, predictor $q$, frozen $D^*$, $z^*$
\State $k\gets\mathrm{round}(e^{u})$, $u\sim\mathcal U(0,\log 20)$; $S\gets$ first $k$ of $\mathcal P$ or $k$ random frames (prob.\ $\frac12$ each)
\State $\rho\gets\mathrm{clip}(0.1\cdot\mathrm{diag},0.6,1.5)$; $X\gets$ 1024 voxels balanced over seen-occ, seen-free, near-hidden-occ, near-hidden-free
\State $T\gets S$
\While{$T$ sees $<95\%$ of the asked near-hidden voxels \textbf{and} $|T\setminus S|<32$}
\State add to $T$ the pool frame that sees the most uncovered asked voxels
\EndWhile
\State student on $S$: codes $\hat z,\hat z'$, features $f_S(X)$, occupancy logits at $X$
\State teacher on $T$ (no gradient): features $\bar f_T(X)$
\State $\mathcal L\gets\mathcal L_{\text{depth}}+\mathcal L_{\text{occ}}+\mathcal L_{\text{BYOL}}+10\,\mathcal L_{\text{keep}}$; AdamW step on $(\theta,q)$
\State $\bar\theta\gets\tau\bar\theta+(1-\tau)\theta$
\end{algorithmic}
\end{algorithm}

\textbf{Settings.} AdamW~\cite{loshchilov2019adamw} with weight decay 0.05, one-cycle learning rate with peak $3\cdot10^{-4}$ and 5\% warm-up~\cite{smith2019superconvergence}, gradient clipping at 1.0, bf16.
The EMA rate $\tau$ rises from 0.996 to 1 on a cosine schedule. The predictor $q$ is an MLP $D\to1024\to D$ with LayerNorm~\cite{ba2016layernorm} and GELU~\cite{hendrycks2016gelu}.
$\mathcal L_{\text{occ}}$ averages the seen and near-hidden questions separately. The variance term of the autoencoder is $\mathrm{relu}(1-\mathrm{std}(z))$.
The output projection and MLP of each attention block start at zero, so each block starts as the identity.
Only training rooms can be loaded: this is asserted before any target is read, and every batch is checked.

\textbf{What the cell restriction keeps.} Attending only within a cell is a design choice, not a lossless approximation of global attention.
We measured it on the 20 test rooms at $k{=}10$. If the trained blocks attended to \emph{all} other-view patches, the kept neighbours would receive 6--7\% of the attention mass, 60$\times$ more than a random set of the same size (0.1\%).
So the cell picks patches that matter far more than average, but most of the mass lies outside it. The model is trained with this restriction from the start.
It uses $kG/2m\approx788\times$ fewer attention scores than global attention at $k{=}100$, and peak memory there is at most 0.35\,GB for all mixers.

\begin{proof}[Proof of \cref{prop:byol}]
Write $a-b=(a-\E[b|S,x])+(\E[b|S,x]-b)$. Since $a$ is a function of $(S,x)$, the cross term has zero conditional mean (tower property), and the second square is the conditional variance.
\end{proof}

\begin{proof}[Proof of \cref{prop:code}]
$\log\mathrm{softmax}$ is 2-Lipschitz in $\ell_\infty$: each $|\Delta a_b|$ and $|\Delta\log\sum e^{a}|$ is at most $\lVert\Delta a\rVert_\infty$. Average over $h$. The second part expands the square.
\end{proof}
\section{Data and the frame pool}
\label{app:data}
\label{app:coverage}

\begin{figure}[H]
\centering
\includegraphics[width=0.55\textwidth]{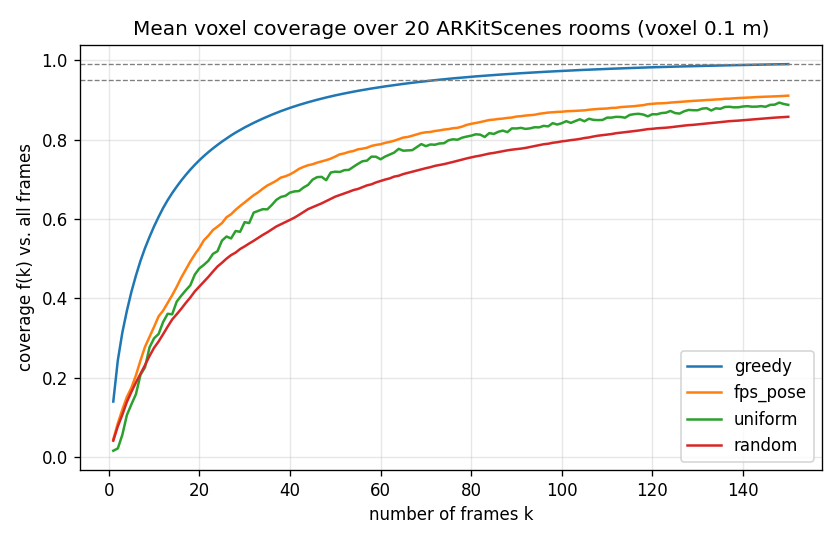}
\caption{\textbf{Voxel coverage vs.\ number of frames} (20 ARKitScenes rooms, 10\,cm voxels), relative to all frames of the video. Blue: the greedy selection we use.}
\label{fig:coverage}
\end{figure}

ARKitScenes~\cite{baruch2021arkitscenes} was captured with an iPad Pro: RGB video, LiDAR depth (with network fill-in), camera trajectories, a mesh per room and 3D boxes of 17 furniture classes.
The 3D-detection set has 4{,}496 training and 551 validation videos. One visit that appears in both official splits was moved to validation.
Training on every frame of every video is not affordable, so \cref{fig:coverage} asks how many frames a room needs.

\textbf{Reading the plot.} Greedy selection reaches 95\% coverage with far fewer frames than pose-based farthest-point sampling, uniform or random selection.
Its curve flattens early, so a pool of 100 greedy frames loses only 3\% of what the full video sees.
Coverage is computed by projecting mesh voxels into frames with a depth-based occlusion test, then running lazy greedy maximum coverage~\cite{nemhauser1978submodular}.
The same data gives the geometric $k_{95}=70$ that \cref{sec:ablation} compares with the learned one.

\section{Depth from RGB}
\label{app:depth}

Depth places each patch in 3D, so the attention prior is only as good as this step.

\textbf{The depth autoencoder.} The encoder $E^*$ takes LiDAR depth (log depth plus a valid mask) through a $14\times14$ patch embedding on the DINOv2 grid, two transformer blocks and a LayerNorm, and outputs a 64-d code per patch.
The decoder $D^*$ turns the code into logits over 32 log-spaced bins. It is a deterministic autoencoder, not a variational one.
It is trained first, on its own, and then frozen. The RGB model never sees LiDAR: it only learns to produce the code that the autoencoder would have given, and reads its depth through the same frozen decoder.
So at test time the sensor is gone, but what it taught remains.

\begin{figure}[H]
\centering
\includegraphics[width=0.6\textwidth]{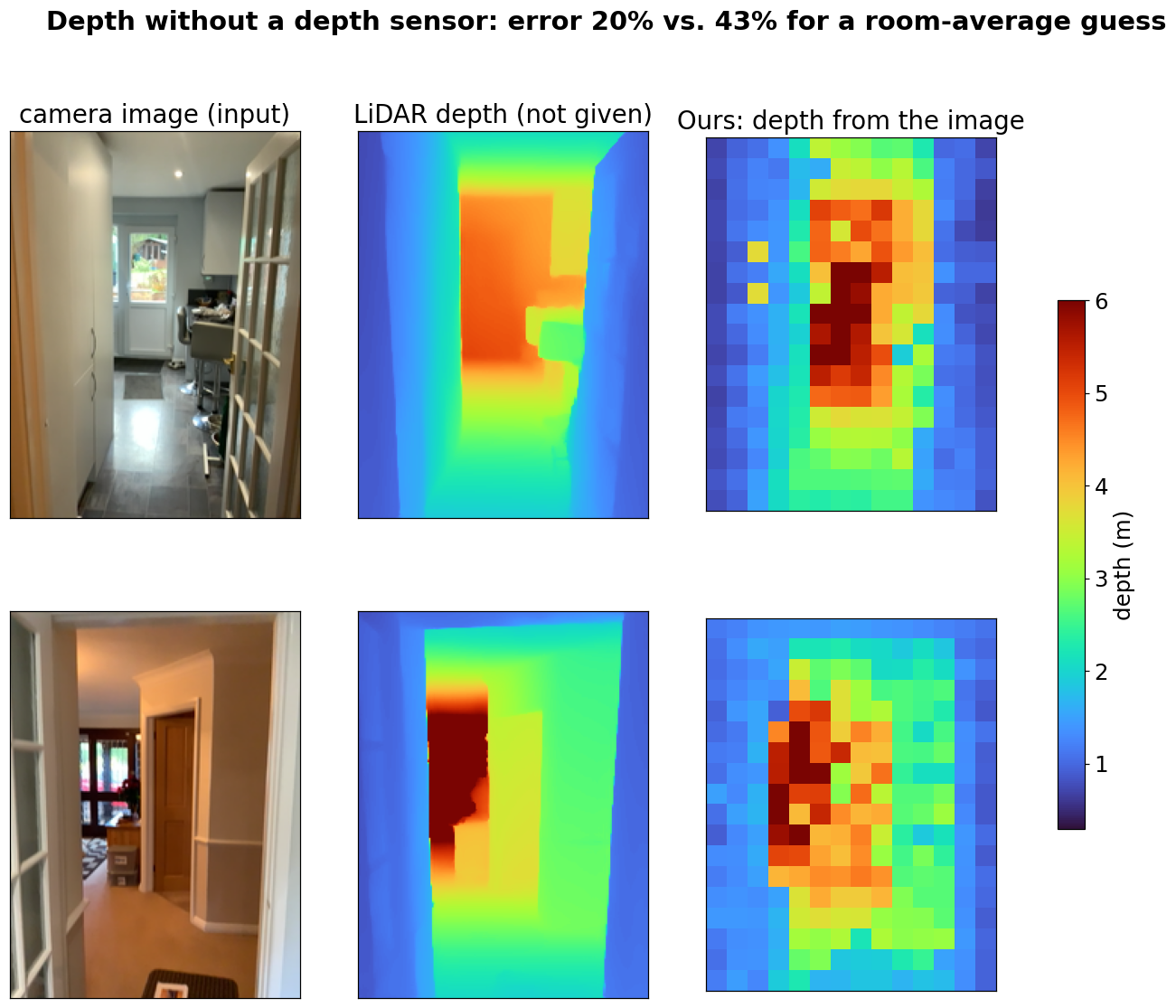}
\caption{\textbf{Depth without a depth sensor at test time.} Two ARKitScenes test frames: input RGB, LiDAR depth (never given to the model), and our patch depth ($14\times18$), decoded by the frozen decoder from the distilled code.}
\label{fig:depth_app}
\end{figure}

\cref{fig:depth_app} shows what the model reads from RGB alone.

\textbf{Reading the plot.} The coarse layout is right: near walls are near, and openings are far. Errors concentrate at depth edges and at far, thin structures.
Over the 20 test rooms, with 10 frames given, the patch-level abs-rel is $0.204\pm0.064$ ($\delta_{1.25}=0.70$).
A per-patch prior computed on training rooms gives 0.433, and the autoencoder itself, which sees LiDAR, gives 0.010.
The model is thus well above the prior but far from the sensor, which is why its uncertainty $\sigma_i$ matters as much as its mean.

\section{The threshold-based teacher on a real room}
\label{app:byol}

\begin{figure}[H]
\centering
\includegraphics[width=\textwidth]{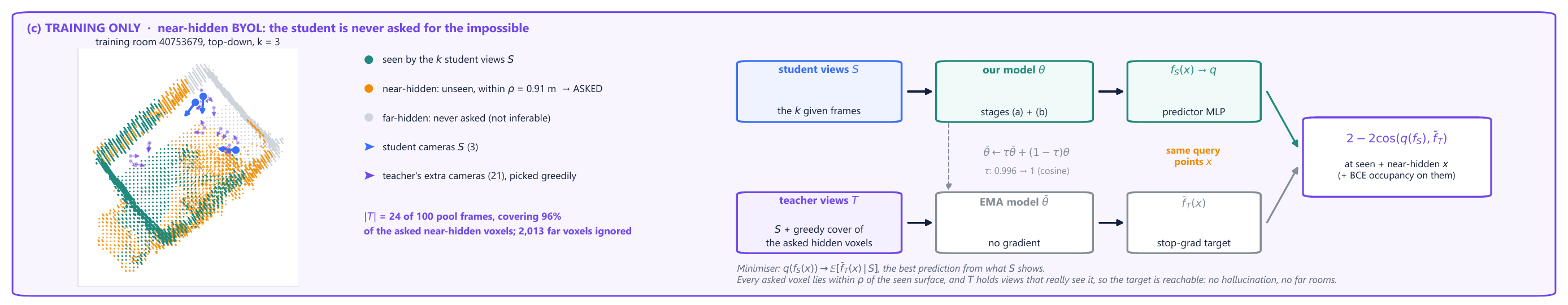}
\caption{\textbf{Near-hidden BYOL on training room 40753679, $k{=}3$.} Left: top-down voxels seen by the 3 student views (teal), near-hidden voxels within $\rho=0.91$\,m that are asked (orange), and far-hidden voxels that are never asked (grey).
Student cameras in blue; the 21 extra teacher cameras in purple. Right: the student--teacher flow.}
\label{fig:byol}
\end{figure}

\cref{fig:byol} shows one training item, with $k{=}3$ student views.

\textbf{Reading the plot.} The student sees one corner of the room, and the 3{,}454 near-hidden voxels form a band around it.
The greedy cover adds 21 frames that look at this band and stops at 95.5\% coverage, so the teacher uses 24 of the 100 pool frames.
The 2{,}013 far-hidden voxels are ignored: nothing in the three views says what is there.
In our old pipeline (rows (c)--(e) of \cref{tab:ablation}) the teacher saw all 100 frames, and the questions lay along rays through the whole room.
Over 800 draws on the 200 training rooms, the teacher has 34 frames on average: 24 for $k\le2$ and 47 for $k\ge11$.

\section{Qualitative results}
\label{app:qual}

Before the averages, we look at what completion means in practice, first for a whole room and then for one object.

\begin{figure}[H]
\centering
\includegraphics[width=0.78\textwidth]{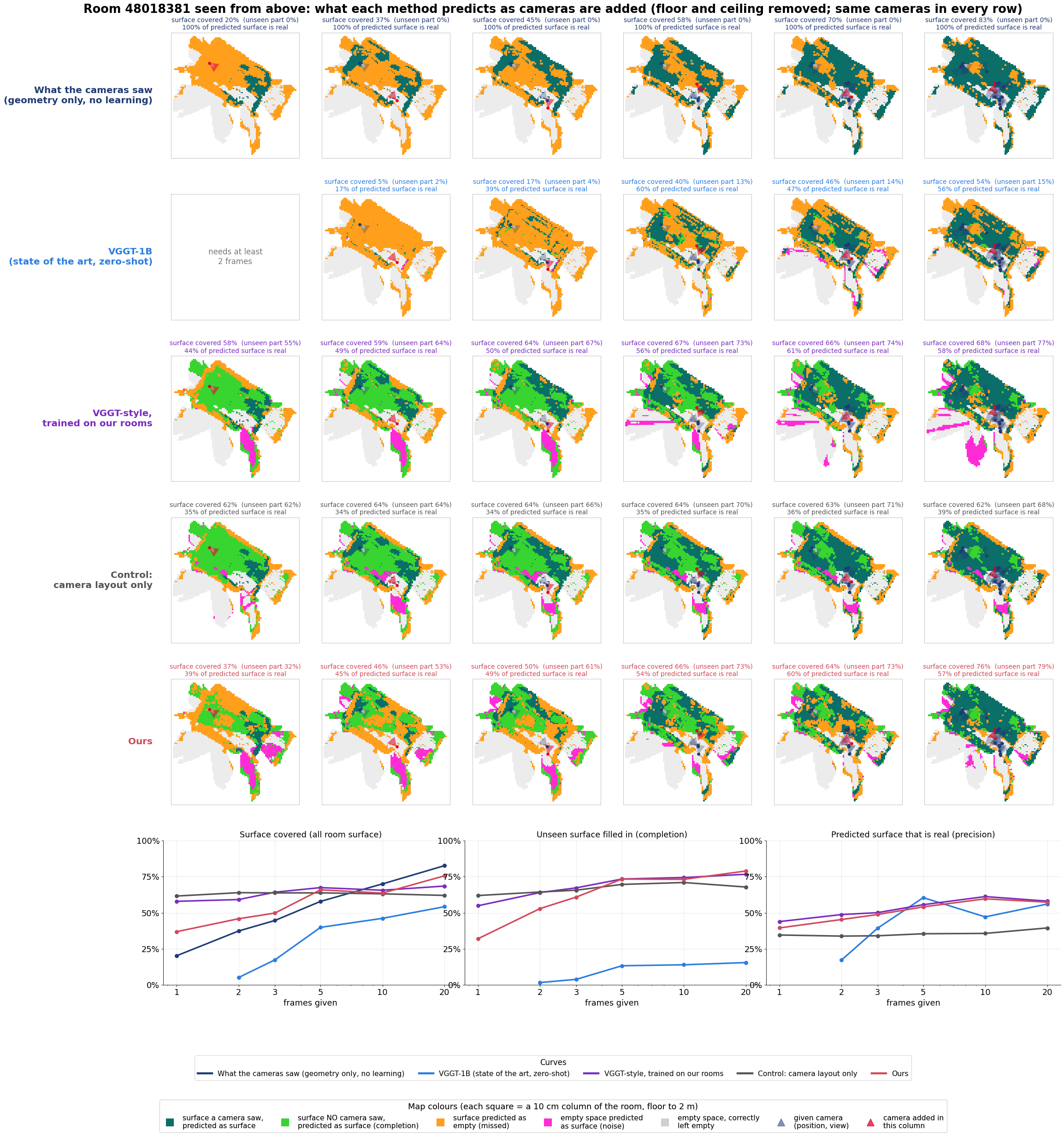}
\caption{\textbf{Test room 48018381 from above as cameras are added} ($k=1,2,3,5,10,20$ from left to right; the same cameras in every row).
Rows: what the cameras saw; VGGT-1B (zero-shot); the VGGT-style model in the old pipeline (row (c) of \cref{tab:ablation}); the control; ours.
Bottom: surface covered, unseen surface filled in, and precision.}
\label{fig:fbf}
\end{figure}

\textbf{A whole room.} \cref{fig:fbf} follows one test room as cameras are added. It includes the released VGGT-1B checkpoint, run zero-shot, as a reference.

\textbf{Reading the plot.} VGGT-1B rebuilds visible surface well, but fills only 2--15\% of the unseen surface.
The control fills a lot from $k{=}1$ but is imprecise, because it predicts walls everywhere (35--39\% of its predicted surface is real).
Ours starts below the control at $k{=}1$, overtakes it from $k{=}5$, and reaches 79\% of the unseen surface at $k{=}20$ with 57\% precision.
Its mistakes (pink) appear near openings and doors, where the layout is ambiguous.

\begin{figure}[H]
\centering
\includegraphics[width=0.80\textwidth]{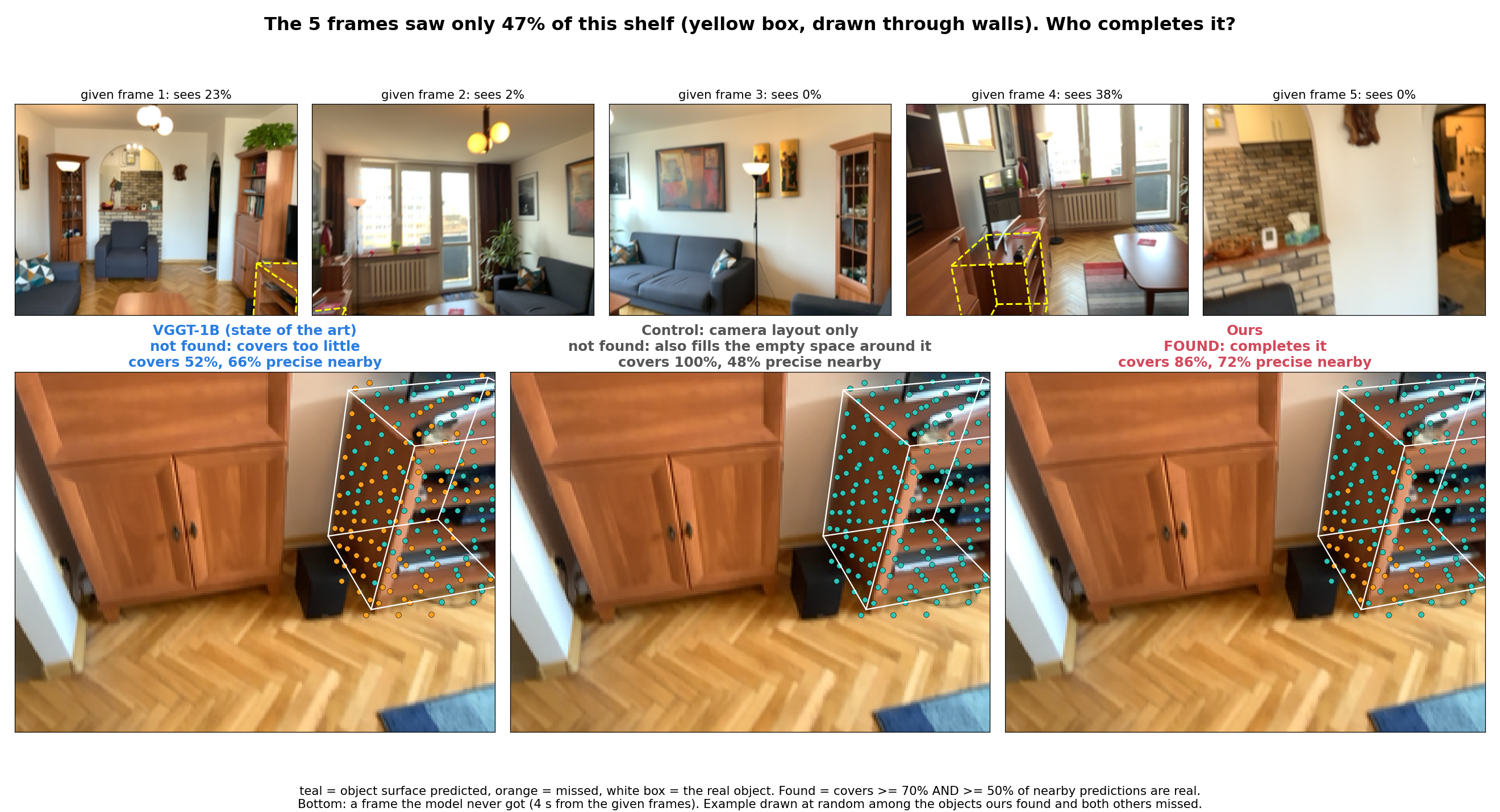}
\caption{\textbf{A partly seen object.} Top: the 5 given ARKitScenes frames see only 47\% of a shelf (yellow box, drawn through walls).
Bottom: a frame the models never got (4\,s away), with predicted surface on the object (teal) and missed surface (orange).}
\label{fig:example_app}
\end{figure}

\textbf{A single object.} A map from above hides what this means for the things in the room. \cref{fig:example_app} zooms in on a shelf that the given frames saw only in part.

\textbf{Reading the plot.} We count an object as \emph{found} if at least 70\% of its surface is predicted and at least 50\% of the nearby predictions are real.
VGGT-1B rebuilds only the visible part. The control fills the box but also the empty space around it, so it fails the precision rule. Ours completes the shelf with 72\% local precision.
This example was drawn at random among the objects ours found and both others missed, so it illustrates the failure modes and not the average case.

\section{Object-level results}
\label{app:objects}

One room and one shelf prove little, so we now count all objects in the 20 test rooms with the same rule.

\begin{figure}[H]
\centering
\includegraphics[width=0.92\textwidth]{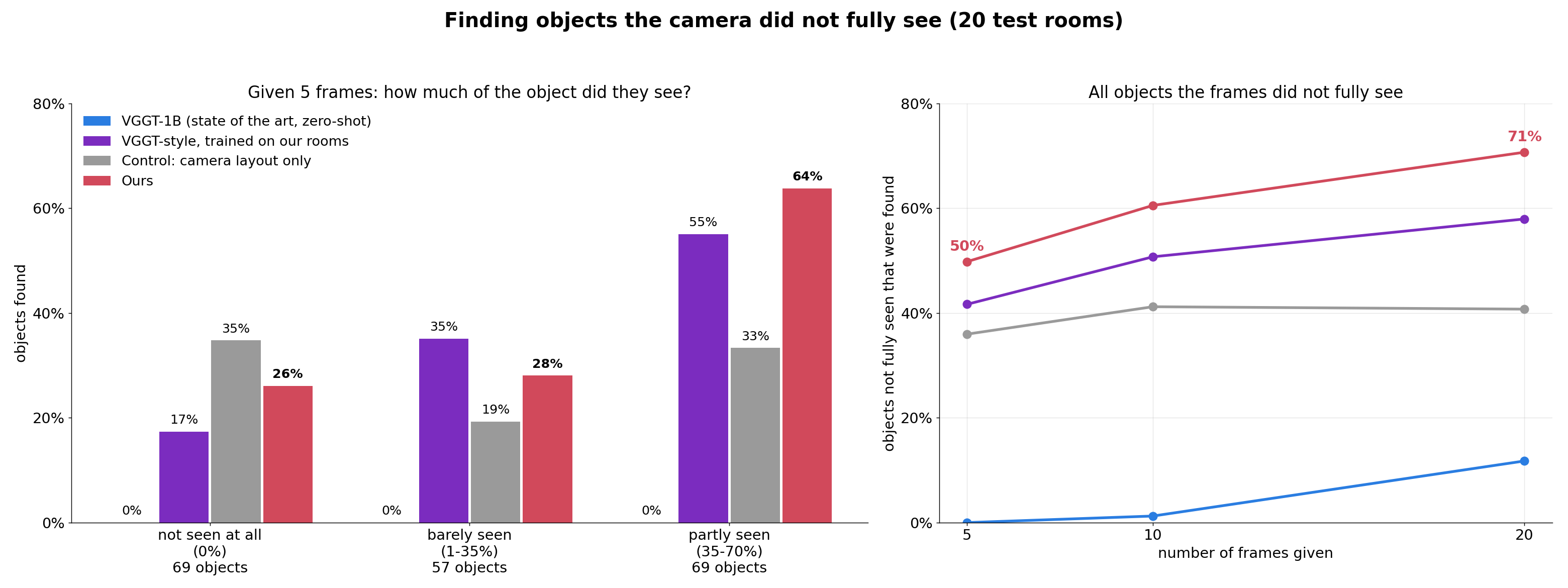}
\caption{\textbf{Finding objects the given frames did not fully see} (20 test rooms, ARKitScenes 3D boxes). Left: with 5 frames, by how much of the object the frames saw. Right: all not-fully-seen objects vs.\ $k$.}
\label{fig:objects}
\end{figure}

\textbf{Reading \cref{fig:objects}.} Among all objects the frames did not fully see, ours finds 50\%, 61\% and 71\% at $k=5,10,20$.
The VGGT-style old-pipeline model finds 42--58\%, the control 36--41\%, and VGGT-1B 0--12\%.
The left panel shows where this comes from. Ours leads on partly seen objects (64\% vs.\ 55\% for the VGGT-style model), but not on barely seen ones (28\% vs.\ 35\%).
On objects not seen at all, the control finds more (35\% vs.\ 26\%), since its ``walls everywhere'' guess sometimes covers furniture by chance.

\begin{figure}[H]
\centering
\includegraphics[width=\textwidth]{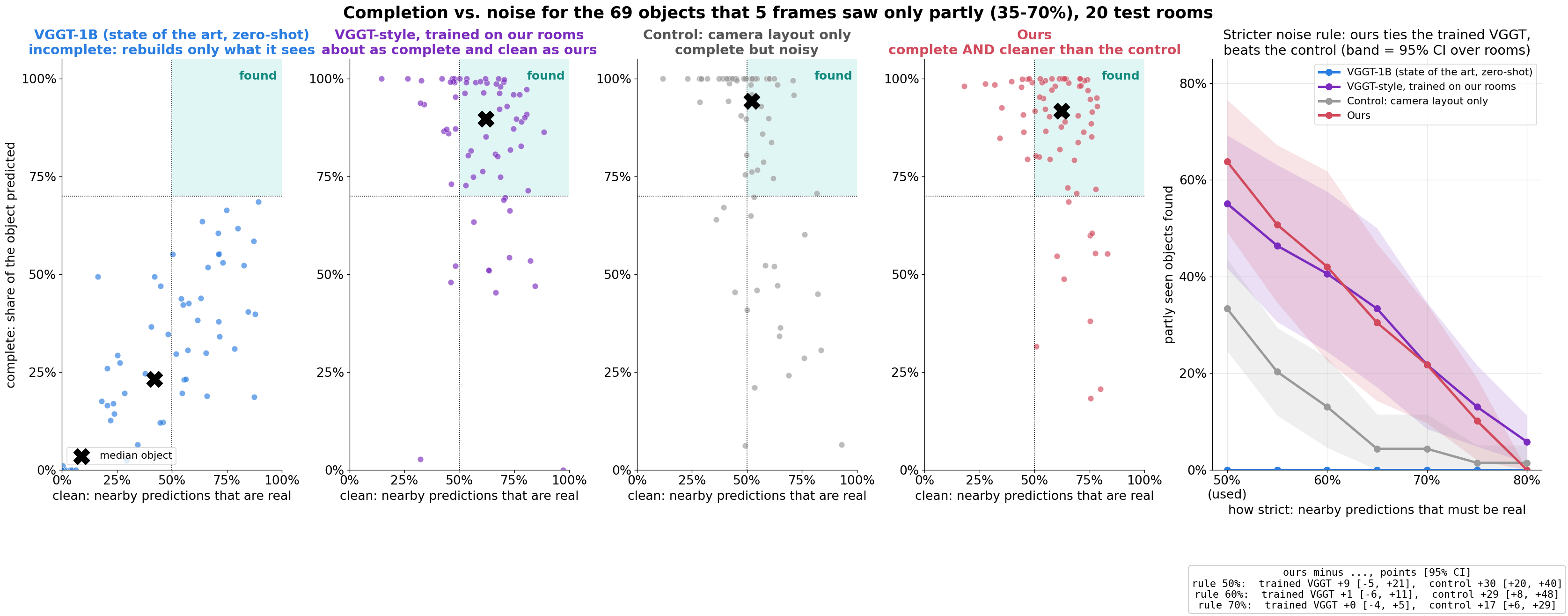}
\caption{\textbf{Completion vs.\ noise} for the 69 objects that 5 frames saw only partly (35--70\%). Each dot is an object: share of its surface predicted (y) vs.\ share of nearby predictions that are real (x).
Right: objects found as the precision rule gets stricter (band = 95\% CI over rooms).}
\label{fig:noise}
\end{figure}

\textbf{Reading \cref{fig:noise}.} A model could find many objects simply by predicting surface everywhere, so this figure plots completeness against noise. A good model puts its dots in the shaded corner: complete and clean.
VGGT-1B is incomplete, the control is complete but noisy, and ours is both complete and cleaner than the control.
Under stricter precision rules ours stays above the control (+17 to +30 points) and ties the trained VGGT-style model.

\section{Full tables}
\label{app:tables}

The main paper reports the numbers that decide the two claims. The complete results are here.

\textbf{The whole room.} \cref{tab:fullroom} scores all labelled voxels, seen and unseen.
Ours has the best AP from $k{=}5$ on, and ties the Point3R mixer for the best IoU on unseen voxels (0.399).
Its $k_{95}=20$ is not the smallest, because it keeps improving with more frames; the streaming prior (b) saturates at $k_{95}=5$, but at a low AP.
The fitted $\tau$ is below one frame for all models: AP rises steeply from $k{=}0$ to $k{=}1$ and then slowly. A single exponential therefore fits poorly, and $k_{95}$ is the more informative of the two numbers.

\begin{table}[h]
\centering
\tiny
\caption{Full-room probe metrics (all labelled voxels, \texttt{evaluate.py}; 20 test rooms). AP at $k$ given frames; IoU on
voxels no frame saw; object AUC; the proposal's $k_{95}$ and $\tau$ from $A(k)=A_\infty(1-e^{-k/\tau})$.}
\label{tab:fullroom}
\setlength{\tabcolsep}{2pt}
\resizebox{0.85\columnwidth}{!}{%
\begin{tabular}{l cccc cc cc}
\toprule
& \multicolumn{4}{c}{AP $\uparrow$} & unseen & object & & \\
\cmidrule(lr){2-5}
Model & $k{=}1$ & $k{=}5$ & $k{=}10$ & $k{=}20$ & IoU@10 & AUC@10 & $k_{95}$ & $\tau$ \\
\midrule
Frozen DINOv2 & .482{\tiny$\pm$.056} & .554{\tiny$\pm$.085} & .580{\tiny$\pm$.091} & .604{\tiny$\pm$.086} & .378{\tiny$\pm$.085} & .758{\tiny$\pm$.080} & 14 & 0.82 \\
(b) streaming prior & .500{\tiny$\pm$.074} & .534{\tiny$\pm$.073} & .542{\tiny$\pm$.072} & .556{\tiny$\pm$.075} & .365{\tiny$\pm$.086} & .728{\tiny$\pm$.064} & 5 & 0.45 \\
(c) VGGT-style, old & .499{\tiny$\pm$.066} & .567{\tiny$\pm$.090} & .601{\tiny$\pm$.100} & .623{\tiny$\pm$.101} & .376{\tiny$\pm$.074} & .780{\tiny$\pm$.082} & 18 & 0.83 \\
(d) two-stream, KL & .509{\tiny$\pm$.072} & .579{\tiny$\pm$.090} & .602{\tiny$\pm$.092} & .626{\tiny$\pm$.092} & .392{\tiny$\pm$.081} & .768{\tiny$\pm$.082} & 15 & 0.75 \\
(e) two-stream, AE & .501{\tiny$\pm$.058} & .576{\tiny$\pm$.083} & .599{\tiny$\pm$.093} & .623{\tiny$\pm$.092} & .392{\tiny$\pm$.084} & .769{\tiny$\pm$.079} & 20 & 0.69 \\
VGGT mixer & .502{\tiny$\pm$.097} & .593{\tiny$\pm$.091} & .613{\tiny$\pm$.102} & .623{\tiny$\pm$.099} & .398{\tiny$\pm$.083} & .783{\tiny$\pm$.089} & 30 & 0.71 \\
CUT3R mixer & .491{\tiny$\pm$.096} & .569{\tiny$\pm$.079} & .599{\tiny$\pm$.090} & .615{\tiny$\pm$.094} & .391{\tiny$\pm$.079} & .772{\tiny$\pm$.085} & 30 & 0.75 \\
Point3R mixer & .495{\tiny$\pm$.080} & .578{\tiny$\pm$.095} & .600{\tiny$\pm$.102} & .620{\tiny$\pm$.103} & .399{\tiny$\pm$.081} & .772{\tiny$\pm$.080} & 15 & 0.73 \\
\textbf{Ours} & .504{\tiny$\pm$.074} & .597{\tiny$\pm$.085} & .624{\tiny$\pm$.093} & .643{\tiny$\pm$.095} & .399{\tiny$\pm$.077} & .779{\tiny$\pm$.087} & 20 & 0.76 \\
\midrule
Position-only control & .482{\tiny$\pm$.071} & .514{\tiny$\pm$.065} & .519{\tiny$\pm$.071} & .525{\tiny$\pm$.073} & -- & -- & -- & -- \\
\bottomrule
\end{tabular}}
\end{table}

\textbf{Every $k$.} \cref{tab:fullcurve} gives Protocol A at every $k$. The conventional models improve with $k$ mainly because more surface becomes visible, while models in our pipeline fill hidden surface from $k{=}1$.

\begin{table}[h]
\centering
\tiny
\caption{Protocol A at every $k$ (20 test rooms, mean{\tiny$\pm$std}).}
\label{tab:fullcurve}
\setlength{\tabcolsep}{2pt}
\resizebox{0.72\columnwidth}{!}{%
\begin{tabular}{l cccccc}
\toprule
& $k{=}1$ & $k{=}2$ & $k{=}3$ & $k{=}5$ & $k{=}10$ & $k{=}20$ \\
\midrule
\multicolumn{7}{l}{\emph{F1}} \\
VGGT conv.\ (own) & -- & .004{\tiny$\pm$.007} & .019{\tiny$\pm$.029} & .025{\tiny$\pm$.025} & .050{\tiny$\pm$.034} & .094{\tiny$\pm$.064} \\
VGGT conv.\ (true) & .024{\tiny$\pm$.015} & .031{\tiny$\pm$.021} & .054{\tiny$\pm$.043} & .091{\tiny$\pm$.058} & .165{\tiny$\pm$.086} & .250{\tiny$\pm$.107} \\
CUT3R conv.\ (own) & .024{\tiny$\pm$.018} & .021{\tiny$\pm$.026} & .058{\tiny$\pm$.059} & .114{\tiny$\pm$.083} & .175{\tiny$\pm$.116} & .269{\tiny$\pm$.141} \\
CUT3R conv.\ (true) & .029{\tiny$\pm$.024} & .053{\tiny$\pm$.035} & .080{\tiny$\pm$.057} & .125{\tiny$\pm$.085} & .226{\tiny$\pm$.126} & .328{\tiny$\pm$.143} \\
Point3R conv.\ (own) & .013{\tiny$\pm$.017} & .013{\tiny$\pm$.017} & .042{\tiny$\pm$.030} & .092{\tiny$\pm$.056} & .166{\tiny$\pm$.112} & .228{\tiny$\pm$.133} \\
Point3R conv.\ (true) & .023{\tiny$\pm$.024} & .044{\tiny$\pm$.039} & .068{\tiny$\pm$.066} & .107{\tiny$\pm$.095} & .194{\tiny$\pm$.129} & .297{\tiny$\pm$.164} \\
VGGT mixer & .482{\tiny$\pm$.054} & .512{\tiny$\pm$.064} & .527{\tiny$\pm$.074} & .549{\tiny$\pm$.073} & .564{\tiny$\pm$.086} & .561{\tiny$\pm$.108} \\
CUT3R mixer & .471{\tiny$\pm$.056} & .506{\tiny$\pm$.064} & .529{\tiny$\pm$.075} & .545{\tiny$\pm$.073} & .558{\tiny$\pm$.082} & .557{\tiny$\pm$.106} \\
Point3R mixer & .472{\tiny$\pm$.056} & .509{\tiny$\pm$.064} & .523{\tiny$\pm$.068} & .551{\tiny$\pm$.059} & .565{\tiny$\pm$.084} & .557{\tiny$\pm$.103} \\
\textbf{Ours} & .483{\tiny$\pm$.057} & .522{\tiny$\pm$.065} & .537{\tiny$\pm$.072} & .558{\tiny$\pm$.071} & .566{\tiny$\pm$.079} & .567{\tiny$\pm$.103} \\
Control & .481{\tiny$\pm$.048} & .503{\tiny$\pm$.054} & .508{\tiny$\pm$.055} & .523{\tiny$\pm$.053} & .523{\tiny$\pm$.078} & .505{\tiny$\pm$.108} \\
\midrule
\multicolumn{7}{l}{\emph{Fill}} \\
VGGT conv.\ (own) & -- & .002{\tiny$\pm$.004} & .010{\tiny$\pm$.016} & .013{\tiny$\pm$.014} & .029{\tiny$\pm$.022} & .063{\tiny$\pm$.047} \\
VGGT conv.\ (true) & .012{\tiny$\pm$.008} & .016{\tiny$\pm$.012} & .029{\tiny$\pm$.025} & .052{\tiny$\pm$.035} & .102{\tiny$\pm$.058} & .175{\tiny$\pm$.087} \\
CUT3R conv.\ (own) & .013{\tiny$\pm$.009} & .011{\tiny$\pm$.014} & .034{\tiny$\pm$.036} & .070{\tiny$\pm$.058} & .122{\tiny$\pm$.090} & .215{\tiny$\pm$.131} \\
CUT3R conv.\ (true) & .015{\tiny$\pm$.013} & .028{\tiny$\pm$.020} & .045{\tiny$\pm$.035} & .074{\tiny$\pm$.056} & .150{\tiny$\pm$.095} & .251{\tiny$\pm$.135} \\
Point3R conv.\ (own) & .007{\tiny$\pm$.009} & .007{\tiny$\pm$.009} & .023{\tiny$\pm$.016} & .054{\tiny$\pm$.035} & .109{\tiny$\pm$.079} & .170{\tiny$\pm$.121} \\
Point3R conv.\ (true) & .012{\tiny$\pm$.013} & .024{\tiny$\pm$.022} & .039{\tiny$\pm$.040} & .064{\tiny$\pm$.064} & .127{\tiny$\pm$.095} & .223{\tiny$\pm$.149} \\
VGGT mixer & .552{\tiny$\pm$.092} & .606{\tiny$\pm$.080} & .601{\tiny$\pm$.082} & .643{\tiny$\pm$.098} & .679{\tiny$\pm$.090} & .703{\tiny$\pm$.071} \\
CUT3R mixer & .535{\tiny$\pm$.095} & .605{\tiny$\pm$.083} & .622{\tiny$\pm$.099} & .656{\tiny$\pm$.102} & .675{\tiny$\pm$.093} & .699{\tiny$\pm$.071} \\
Point3R mixer & .539{\tiny$\pm$.097} & .632{\tiny$\pm$.080} & .631{\tiny$\pm$.074} & .671{\tiny$\pm$.080} & .688{\tiny$\pm$.076} & .712{\tiny$\pm$.061} \\
\textbf{Ours} & .563{\tiny$\pm$.113} & .642{\tiny$\pm$.103} & .643{\tiny$\pm$.087} & .678{\tiny$\pm$.101} & .693{\tiny$\pm$.083} & .728{\tiny$\pm$.066} \\
Control & .676{\tiny$\pm$.062} & .693{\tiny$\pm$.056} & .687{\tiny$\pm$.067} & .700{\tiny$\pm$.079} & .682{\tiny$\pm$.097} & .661{\tiny$\pm$.109} \\
\midrule
\multicolumn{7}{l}{\emph{Precision}} \\
VGGT conv.\ (own) & -- & .107{\tiny$\pm$.206} & .215{\tiny$\pm$.226} & .261{\tiny$\pm$.200} & .403{\tiny$\pm$.246} & .417{\tiny$\pm$.211} \\
VGGT conv.\ (true) & .417{\tiny$\pm$.180} & .389{\tiny$\pm$.125} & .416{\tiny$\pm$.160} & .450{\tiny$\pm$.160} & .503{\tiny$\pm$.170} & .518{\tiny$\pm$.190} \\
CUT3R conv.\ (own) & .407{\tiny$\pm$.176} & .265{\tiny$\pm$.254} & .316{\tiny$\pm$.182} & .409{\tiny$\pm$.182} & .381{\tiny$\pm$.169} & .423{\tiny$\pm$.166} \\
CUT3R conv.\ (true) & .396{\tiny$\pm$.155} & .422{\tiny$\pm$.142} & .444{\tiny$\pm$.172} & .474{\tiny$\pm$.152} & .527{\tiny$\pm$.164} & .541{\tiny$\pm$.145} \\
Point3R conv.\ (own) & .328{\tiny$\pm$.222} & .351{\tiny$\pm$.255} & .366{\tiny$\pm$.219} & .383{\tiny$\pm$.165} & .413{\tiny$\pm$.199} & .422{\tiny$\pm$.149} \\
Point3R conv.\ (true) & .323{\tiny$\pm$.174} & .369{\tiny$\pm$.180} & .410{\tiny$\pm$.185} & .434{\tiny$\pm$.170} & .507{\tiny$\pm$.180} & .537{\tiny$\pm$.178} \\
VGGT mixer & .438{\tiny$\pm$.068} & .449{\tiny$\pm$.070} & .476{\tiny$\pm$.086} & .491{\tiny$\pm$.088} & .495{\tiny$\pm$.105} & .484{\tiny$\pm$.123} \\
CUT3R mixer & .431{\tiny$\pm$.066} & .443{\tiny$\pm$.078} & .471{\tiny$\pm$.092} & .480{\tiny$\pm$.097} & .490{\tiny$\pm$.108} & .480{\tiny$\pm$.124} \\
Point3R mixer & .430{\tiny$\pm$.063} & .433{\tiny$\pm$.074} & .456{\tiny$\pm$.088} & .482{\tiny$\pm$.093} & .494{\tiny$\pm$.112} & .476{\tiny$\pm$.125} \\
\textbf{Ours} & .437{\tiny$\pm$.065} & .446{\tiny$\pm$.060} & .470{\tiny$\pm$.084} & .484{\tiny$\pm$.084} & .492{\tiny$\pm$.102} & .481{\tiny$\pm$.119} \\
Control & .382{\tiny$\pm$.072} & .404{\tiny$\pm$.082} & .415{\tiny$\pm$.091} & .432{\tiny$\pm$.093} & .450{\tiny$\pm$.132} & .441{\tiny$\pm$.152} \\
\bottomrule
\end{tabular}}
\end{table}

\end{document}